\documentclass[11pt]{article}

\usepackage[top=1in, bottom=1in, left=1in, right=1in]{geometry}

\usepackage{microtype}
\usepackage{amsmath,amssymb}
\usepackage{lmodern}
\usepackage{graphicx}
\usepackage{booktabs}
\usepackage{caption}
\usepackage{xcolor}
\usepackage{titletoc}
\usepackage[section]{placeins}
\usepackage{latexsym}
\usepackage{epsfig}
\usepackage{tikz}
\usepackage{mathrsfs}
\usepackage[toc,page]{appendix}
\usepackage{bbm}
\usepackage{ytableau}
\usepackage{tkz-berge}
\usepackage[linesnumbered, ruled, vlined]{algorithm2e}
\usepackage{array}
\usepackage{multirow}
\renewcommand{\arraystretch}{2} 
\usepackage[utf8]{inputenc} % allow utf-8 input
\usepackage[T1]{fontenc}    % use 8-bit T1 fonts
\usepackage{url}            % simple URL typesetting
\usepackage{amsfonts}       % blackboard math symbols
\usepackage{nicefrac}       % compact symbols for 1/2, etc.
\usepackage{subcaption}
\usepackage{float}
\usepackage{mathtools}
\usepackage{amsthm}
\usepackage{enumitem}
\usepackage{tabularx}
\usepackage{siunitx}
\usepackage{bm}
\usepackage{tcolorbox}
\theoremstyle{plain}
\usepackage{wrapfig}
\usepackage{etoc}
\usepackage[table,dvipsnames]{xcolor}
\usepackage{natbib}
\usepackage{hyperref}
\hypersetup{
    colorlinks,
    linkcolor={red!80!black},
    citecolor={blue!100!black},
}
\colorlet{linkequation}{blue}

\theoremstyle{definition}

\theoremstyle{remark}

\tcbuselibrary{theorems}
\newtcbtheorem[number within=section]{mainresult}{Main Result}%
{colback=blue!5!white,colframe=blue!75!black,
 fonttitle=\bfseries, boxed title style={size=small}}%
{mr}
\usepackage[dvipsnames]{xcolor}

\usepackage{soul}

\title{\bfseries 
Scaling Laws for End-to-End LeVJEPA Pretraining:\\ Compute- and Data-Efficient Representation Learning
}

\author{%
  \parbox{0.95\textwidth}{\centering
    Andy Zeyi Liu$^{1,*}$ \quad Haoran Sun$^{1,*}$ \quad Yagiz Devre$^{1}$ \quad
    Lukas Kuhn$^{2}$ \quad Michael Li$^{1}$\\[0.3em]
    Lucas Maes$^{3}$ \quad Lucas Baker$^{4}$ \quad Randall Balestriero$^{5,\dagger}$ \quad
    John Sous$^{1,\dagger,\ddagger}$%
  }%
}

\date{}
\begin{document}

% comments
\newcommand{\JS}[1]{{\color{blue}\textbf{[JS:]} #1}}
\makeatletter
\newcommand{\AL@float}{\color{red}\def\normalcolor{\color{red}}}
\NewDocumentCommand{\AL}{+m}{{%
  \leavevmode\color{red}%
  \expandafter\def\expandafter\@floatboxreset\expandafter{\@floatboxreset\AL@float}%
  AL: #1}}
\makeatother

\maketitle

\begingroup\renewcommand{\thefootnote}{}%
\footnotetext{%
$^{1}$Yale University.
$^{2}$German Cancer Research Center \& German Cancer Consortium.
$^{3}$Mila \& Universit\'e de Montr\'eal.
$^{4}$Jump Trading.
$^{5}$Brown University.
$^{*}$Equal contribution.
$^{\dagger}$Equal advising.
$^{\ddagger}$Corresponding author: \texttt{john.sous@yale.edu}.
}%
\endgroup

\vspace{-5mm}
\begin{abstract}
The Joint-Embedding Predictive Architecture (JEPA) is a new paradigm of machine learning that learns and predicts in representation space rather than input space, and has thus received wide interest due to its promise in vision and robotics. However, until now, there has been no systematic study of how JEPA pretraining scales. In this work, we study a video JEPA model, LeVJEPA, and derive its scaling laws for encoders of 5.5M--1.01B parameters pretrained on approximately 170,000 hours of video data. We establish an empirical scaling law for training to convergence, a protocol that reflects the current practice of training for more than one pass over data mixtures due to the limited amount of available data. We show that the test loss correlates strongly with downstream performance on tasks across image recognition, video understanding, and robotic manipulation as a function of scale, indicating that the reduction in test loss predicted by our scaling law translates into improved capabilities. We further study the limit of fresh data by fitting a scaling law over one nominal pass, composed mostly of fresh data, and make contact with scaling laws found in the prior literature. Both scaling laws show that LeVJEPA is data efficient, more so on fresh data, and that its compute-optimal allocation assigns a larger share of additional compute to model size than to data. On fresh data, the compute-optimal data size grows nearly as the square root of the model size, suggesting that training on fresh data at larger scales may be possible with aggressive scaling of model parameters, which becomes more useful as fresh data become harder to obtain.
\end{abstract}

\begin{figure}[H]
    \centering
    \includegraphics[width=\linewidth]{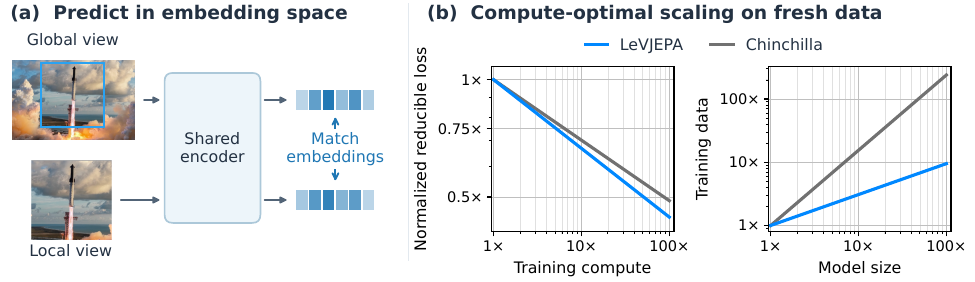}
    \caption{\small\textbf{LeVJEPA compute-optimal scaling on fresh data.}
    (a) A global view and local views of the same video clip are passed through a shared encoder, which learns to predict the global embedding from each local embedding.
    (b) Fresh-data limit of our nominal-pass scaling law, compared with Chinchilla~\citep{hoffmann2022training}. The reducible loss decreases with training compute as $C^{-0.176}$ for LeVJEPA and $C^{-0.154}$ for Chinchilla (left), and the amount of training data, $T_\star$ (clips for LeVJEPA, tokens for Chinchilla), grows with model size, $N_\star$, as $N_\star^{0.49}$ and $N_\star^{1.19}$, respectively (right).}
    \label{fig:teaser}
\end{figure}

\section{Introduction}
\label{sec:introduction}

The discovery of neural scaling laws~\citep{hestness2017deep,kaplan2020scaling,hoffmann2022training}, equations derived from empirical measurements that describe the scaling behavior of neural networks, demonstrated that learned capabilities do not saturate quickly with increasing compute, model size, or data, but instead improve as a power law. This has motivated massive investment in scaling as a route to sustained growth in capabilities, leading to frontier models that may outperform humans in coding~\citep{ficek2026posttraining}, mathematics~\citep{tsoukalas2026formal,openai2026navierstokes}, and the natural sciences~\citep{bubeck2025early,gottweis2026coscientist,landreman2026equilibria}. Despite this rapid growth, a fundamental question persists, namely whether it is possible to arrive at empirical scaling laws, for models trained to learn practical capabilities, whose exponents differ notably from the exponents established in the pioneering work of \citet{hoffmann2022training} (Chinchilla) and since found to change only modestly in other settings, such as video diffusion transformers~\citep{ge2026chimeradesigningchinchillascalinghybrid}, recurrent architectures for language~\citep{beck2026xlstmscaling}, and text encoders~\citep{dervishi2025training}. Such a departure from the Chinchilla paradigm, if realized, would stimulate investment in understanding how compute, data, or model parameters could be utilized more efficiently, thus contributing to greater capabilities at possibly reduced cost.

In this work, we provide one such example, a latent-space predictive architecture trained on video data (Figure~\ref{fig:teaser}). We focus on the Joint-Embedding Predictive Architecture (JEPA)~\citep{lecun2022path,assran2023self,murlabadia2026vjepa21}, a promising class of architectures that has received considerable recent attention. These models take a philosophically different approach from the input-space models widely deployed in current AI infrastructure, and are instead built on the premise that a model learns better representations if it is forced to minimize the loss in a learned low-dimensional latent space (Figure~\ref{fig:teaser}(a)). From a statistical perspective, these models offer more promise because they are built with the goal of learning the effective degrees of freedom that are most pertinent for prediction, a step toward world models, i.e., models whose representation of the environment supports prediction and planning. In other words, these models do not learn to predict the best next token given the current sequence, but instead learn to predict the best representation of the input sequence, which suggests an ability for abstract tasks. Indeed, JEPA models have demonstrated strong performance in image and video understanding, visual representation learning, and robotic manipulation~\citep{bardes2024revisiting,assran2025vjepa2,kuhn2026levjepa,zholus2026robojepa}. An open question, however, is whether JEPA models can be trained at scale to obtain improved capabilities. While there exist attempts to scale up vision models\footnote{Some of these studies rely on supervised~\citep{zhai2022scaling} or language-supervised~\citep{cherti2023reproducible} objectives, unlike JEPA, which uses a self-supervised learning objective.} with a focus on downstream performance~\citep{zhai2022scaling,cherti2023reproducible,fan2025scaling,assran2025vjepa2}, it is unclear whether the performance of JEPA models scales predictably or saturates.

We empirically derive the scaling laws of LeVJEPA~\citep{kuhn2026levjepa}, a JEPA model for video. We pretrain encoders of six sizes, ranging from 5.5 million to 1.01 billion parameters, on approximately 170,000 hours of video data. We adapt a training recipe, tuned on ViT-B, with optimization improvements (e.g., the use of the Muon optimizer~\citep{jordan2024muon}), and apply it across model sizes and data subsets, showing that training remains stable with increasing scale and that the test loss is predicted by a scaling law. We devise a scaling law for training to convergence (our main scaling law), which provides a clear prescription to practitioners on how to scale data and model size in a compute-optimal fashion, and demonstrate that the decrease of the test loss with scale correlates with improved downstream capabilities. We further devise a second scaling law for training on mostly fresh data\footnote{Video pretraining relies on a mixture of datasets of very different sizes, sampled with fixed weights to maintain the diversity of the training data, so that the smaller datasets are repeated many times before the largest completes its first pass (Section~\ref{sec:one-pass}). Therefore, a pass over fully fresh data cannot be realized in our current setting.} (our nominal-pass scaling law), and use it to make contact with existing scaling laws in the empirical literature. We summarize our main results as follows.

\begin{itemize}[leftmargin=*,noitemsep,topsep=0pt]
    \item \textbf{A training recipe stable with increasing scale.} Improving upon LeVJEPA~\citep{kuhn2026levjepa}, we establish a training protocol using the Muon optimizer, which we demonstrate to be stable under the transfer of hyperparameters to increased scale of compute, data, and model size, and which we dub LeVJEPA 1.6. This demonstrates that LeVJEPA is a model for learning vision capabilities at scale, with an easy-to-follow training recipe.

    \item \textbf{LeVJEPA scaling laws.} We show that the LeVJEPA pretraining test loss follows power laws in model size $N$ and data size $D$, and decreases predictably with training compute $C$, both when training to convergence, as commonly practiced due to limited data, giving our main scaling law (Figure~\ref{fig:scaling-overview}), and when training for one nominal pass, defined as one pass over the largest dataset in our data mixture, giving our nominal-pass scaling law (Eq.~\eqref{eq:first-pass-fit}). The two scaling laws predict held-out runs with comparable accuracy, with mean absolute percentage errors of 1.3\% and 1.7\%, respectively (Table~\ref{tab:fit-comparison}). Our main scaling law is principled for the current paradigm of training vision models on repeated data, with data mixtures whose components are repeated at different rates. Our nominal-pass scaling law is principled at large scales, when most of the data are fresh. Both scaling laws exhibit a compute scaling comparable to or better than the $C^{-0.154}$ scaling of Chinchilla~\citep{hoffmann2022training}. The compute-optimal reducible loss of our main scaling law decreases with an average slope of $-0.143$ (Figure~\ref{fig:scaling-overview}(a)), and that of our nominal-pass scaling law decreases as $C^{-0.176}$ on fresh data (Figure~\ref{fig:teaser}(b), left), motivating further investment in the curation of high-quality video data at scale.

    \item \textbf{Compute-optimal scaling laws.} We derive compute-optimal scaling laws and find that LeVJEPA, whether trained to convergence or for one nominal pass, exhibits a data exponent larger than its model exponent, implying that it is data efficient. The compute-optimal number of training clips, $T_\star$, scales sublinearly with model size, $N_\star$, in both settings, in contrast to established scaling laws, in which data grow approximately linearly with model size on fresh data~\citep{hoffmann2022training} and faster than model size in the data-constrained regime~\citep{muennighoff2025scalingdataconstrainedlanguagemodels}. On fresh data, we show that this becomes close to a square-root scaling, $T_\star\propto N_\star^{0.49}$ (Figure~\ref{fig:teaser}(b), right), which implies that, at scale, a limited amount of high-quality fresh data would suffice to train for one pass, as long as encoder sizes are scaled aggressively.

    \item \textbf{Test loss correlates with downstream performance.} We evaluate our converged pretrained models on downstream tasks across image recognition, video understanding, and robotic manipulation. Performance generally improves as we scale up the model and, more importantly, a lower test loss correlates strongly with better performance (Pearson's $|r|$ between 0.87 and 0.99). This establishes the test loss as a useful signal of representation quality as a function of scale, and suggests that our scaling laws translate into improved downstream capabilities, even prior to any mid- or post-training.
\end{itemize}

\section{Preliminaries}
\label{sec:method}
In this section, we introduce the architecture, the data used in pretraining and fine-tuning runs, the training protocol, and the downstream evaluations.

\subsection{Model Architecture}

\begin{figure}[h]
    \centering
    \includegraphics[width=\linewidth]{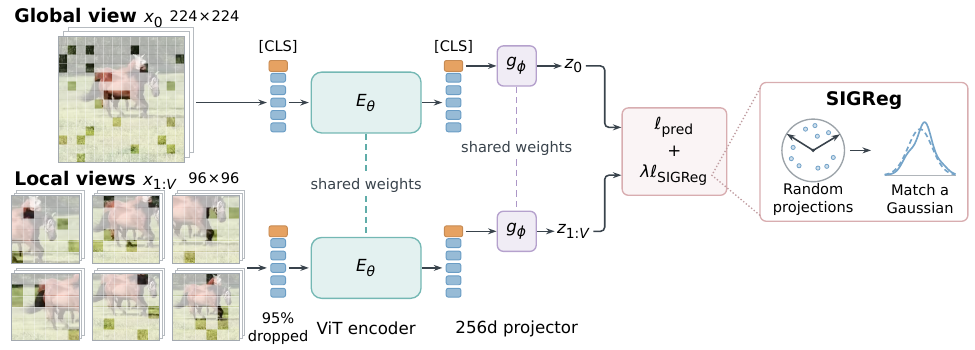}
    \caption{\small\textbf{LeVJEPA pretraining architecture.} One global view ($224\times224$) and six local views ($96\times96$) are constructed from each 16-frame clip. For each view, 95\% of the patch tokens are randomly dropped (faded patches), and the retained tokens are passed through a shared ViT encoder, whose \texttt{[CLS]} output is mapped by a projector to a 256-dimensional embedding. The prediction loss (Eq.~\eqref{eq:prediction-loss}) penalizes the distance between each local embedding and the global embedding of the same clip, and SIGReg (Eq.~\eqref{eq:sigreg-loss}) forces the distribution of the embeddings to follow an isotropic Gaussian.}
    \label{fig:model-architecture}
\end{figure}

Training on video data poses a computational challenge because a video clip, made of several frames, is divided into a sequence of patch tokens to be consumed by the model, and so even a few seconds of video become thousands of patch tokens. To circumvent this challenge, we adapt the LeVJEPA training recipe~\citep{kuhn2026levjepa}, which processes only a small random fraction of the patch tokens after embedding and thereby cuts this cost by roughly an order of magnitude. As shown in Figure~\ref{fig:model-architecture}, we employ a model architecture consisting of a video Vision Transformer (ViT) encoder $E_\theta$ and a projector $g_\phi$. Each input clip is chosen to contain 16 frames (2~s at 8~fps), from which we construct one global view $x_0$ at full resolution, $224\times 224$ in our case, and $V$ local views $x_1,\ldots, x_V$ at resolution $96\times 96$ ($V=6$ in our experiments; see Section~\ref{sec:protocol}). Each local view is obtained as a random spatial crop of the clip, resized to $96\times96$ and photometrically augmented, with the same cropping and augmentation applied to every frame. The global and local views are constructed from the same 16 frames, and thus share the same temporal window and differ only in spatial crop, resolution, and augmentation.

Each view is then passed separately through a single encoder $E_\theta$, yielding an output $E_\theta(x_0)$ for the global view and $E_\theta(x_v)$ for each local view. Within the encoder, each frame is divided into $16\times16$ patches and each patch is linearly projected to a patch token. Following LeVJEPA, we randomly discard 95\% of the patch tokens of each view before the transformer blocks. For each view, the retained patch tokens from all 16 frames form one sequence, to which we prepend a learnable \texttt{[CLS]} token. We use block-causal attention in the ViT encoder, i.e., patch tokens attend to all tokens in their own frame and in earlier frames, but not to later frames. By attending to all retained patch tokens in the sequence, the \texttt{[CLS]} token aggregates their information into a single summary vector of the view. Patch tokens do not attend to the \texttt{[CLS]} token, which prevents information from future frames from reaching earlier patch tokens through \texttt{[CLS]}. The causal mask thus restricts information flow inside the encoder, enforcing that the representation of each frame depends only on the current and earlier frames, a choice made for inference efficiency (earlier frames need not be encoded again when a new frame arrives, so the representation of a video is extended one frame at a time at a constant cost per frame)~\citep{kuhn2026levjepa}. In our setting, the causal mask is not used for causal prediction. This can be seen through the fact that only the \texttt{[CLS]} output, which aggregates the information of all 16 frames, enters the training objective. For each view, the projector maps it to an embedding $z_v=g_\phi\!\left(E_\theta(x_v)_{\texttt{[CLS]}}\right)\in\mathbb{R}^{256}$.

The training objective is
\begin{equation}
    \ell= \ell_{\rm pred}+\lambda \ell_{\rm SIGReg},
    \label{eq:training-loss}
\end{equation}
where $\lambda$ weights the regularizer ($\lambda=0.06$; see Section~\ref{sec:protocol}). The prediction loss $\ell_{\rm pred}$ penalizes the squared distance between each local embedding $z_v$ and the global embedding $z_0$ of the same clip:
\begin{equation}
   \ell_{\mathrm{pred}}
    =\frac{1}{V}\sum_{v=1}^{V}\mathbb{E}
      \left[\frac{1}{256}\lVert z_0-z_v\rVert_2^2\right].
    \label{eq:prediction-loss}
\end{equation}
Minimizing $\ell_{\rm pred}$ forces the encoder to match the embedding of each local view to that of the global view, enabling it to infer the content of the whole clip from its smaller parts. This objective thus trains the model to predict representations across spatial views of the same clip (not future frames from past frames), similar to V-JEPA~\citep{bardes2024revisiting,assran2025vjepa2}. $\ell_{\rm SIGReg}$ is the Sketched Isotropic Gaussian Regularization (SIGReg) loss introduced in LeJEPA~\citep{balestriero2025lejepa}, which prevents representation collapse (where embeddings of different inputs converge to a low-dimensional subspace) by forcing the distribution of embeddings to follow an isotropic Gaussian. 

In practice, SIGReg projects the embeddings onto $M$ random unit directions ($M=1024$) and compares the empirical characteristic function of each one-dimensional projection with that of a standard Gaussian. Our distributed implementation samples the projection directions independently on each worker (i.e., each GPU) and averages the local empirical characteristic functions across workers before computing the penalty. Specifically, for $R$ workers with $b$ clips each, we use
\begin{align}
    \widehat{\psi}_{v,m}(\omega)
    &=\frac{1}{Rb}\sum_{r=1}^{R}\sum_{j=1}^{b}
      e^{\mathrm{i}\omega a_{r,m}^{\mathsf T}z_{v,r,j}}, \nonumber\\
    \ell_{\mathrm{SIGReg}}
    &=\frac{Rb}{(V+1)M}\sum_{v=0}^{V}\sum_{m=1}^{M}
      \int_{\mathbb{R}}
      \left|\widehat{\psi}_{v,m}(\omega)-e^{-\omega^2/2}\right|^2
      e^{-\omega^2/2}\,\mathrm{d}\omega,
    \label{eq:sigreg-loss}
\end{align}
where $z_{v,r,j}$ is the embedding of view $v$ for clip $j$ on worker $r$, $a_{r,m}$ is the $m$-th unit direction sampled on worker $r$, and $\omega\in\mathbb{R}$ is the Fourier variable conjugate to the projection $a_{r,m}^{\mathsf T}z$. This differs from the original LeJEPA implementation, which uses the same directions on all workers. See Appendix~\ref{app:production-training} for details.

\subsection{Data}
\label{sec:data}

\textbf{Pretraining data.} Because publicly available datasets cover a limited range of content, it is common to use mixtures of datasets in video pretraining to increase the diversity of the training data to improve learned capabilities. Our pretraining mixture combines four video datasets, totaling approximately 170,000 hours. BVD-V-55M (BVD)~\citep{hochlehnert2026laionbvd} contains scene clips extracted from web videos. PE Video~\citep{bolya2025perception}, released with Perception Encoder, contributes diverse, curated videos selected for motion. K710 combines the Kinetics-400, Kinetics-600, and Kinetics-700 human-action datasets~\citep{bardes2024revisiting}. Something-Something v2 (SSv2)~\citep{goyal2017something} consists of short videos of people manipulating everyday objects. Table~\ref{tab:data-mixtures} summarizes these datasets, including their sizes and sampling weights, i.e., the fraction of training clips drawn from each dataset. We fix the sampling weights, since sampling in proportion to size would leave the smaller datasets almost unseen, and sampling all datasets equally would repeat the smaller ones many times during training. We roughly follow the V-JEPA~2.1 recipe~\citep{murlabadia2026vjepa21} for mixing the data, in which the largest dataset receives about 70\% of the samples, but we lower the weight of SSv2 from 17\% to 5\% to avoid tailoring the pretraining mixture to SSv2, given that it is also used as a downstream benchmark.

\begin{table}[h]
    \centering
    \small
    \caption{\small Datasets used for pretraining and robotics fine-tuning.
    Hours are computed after resampling to 8 fps. DROID records each episode with three cameras; our counts and hours include all three camera views of each episode. Sampling weights give the percentage of training clips drawn from each dataset in each stage; the fine-tuning weights of the pretraining datasets form the 10\% replay.}
    \label{tab:data-mixtures}
    \setlength{\tabcolsep}{5pt}
    \renewcommand{\arraystretch}{1.1}
    \begin{tabular}{@{}l
        S[table-format=8.0]
        S[table-format=6.0]
        S[table-format=2.0]
        S[table-format=2.1]@{}}
        \toprule
        & & & \multicolumn{2}{c}{Sampling weight (\%)} \\
        \cmidrule(l){4-5}
        Dataset & {Entries} & {Hours} & {Pretraining} & {Fine-tuning} \\
        \midrule
        BVD-V-55M         & 45058065 & 163959 & 70   & 7   \\
        PE Video          & 975620   & 4533   & 15   & 1.5 \\
        K710              & 633958   & 1497   & 10   & 1   \\
        SSv2              & 156432   & 168    & 5    & 0.5 \\
        \midrule
        DROID             & 268731   & 1476   & {--} & 20  \\
        AgiBot World Beta & 913744   & 14397  & {--} & 40  \\
        Egocentric-100K   & 155056   & 7745   & {--} & 30  \\
        \bottomrule
    \end{tabular}
\end{table}

To obtain the 16-frame (2~s) clips used as model input, we resample all videos (which come at different frame rates) to 8 fps and divide each video into 64-frame (8~s) segments, retaining the shorter final segment of any video whose length is not a multiple of 64 frames. Each training clip is drawn by first selecting a dataset according to the sampling weights, from which a segment is sampled without replacement. Within each dataset, segments are visited in a shuffled order, and once every segment has been visited, completing a pass, the order is reshuffled and a new pass begins. Each visit samples a random starting frame for a 16-frame clip within the segment. Figure~\ref{fig:data-sampling} illustrates this procedure. See Appendix~\ref{app:data-processing} for preprocessing details.

\begin{figure}[htb]
    \centering
    \includegraphics[width=\linewidth]{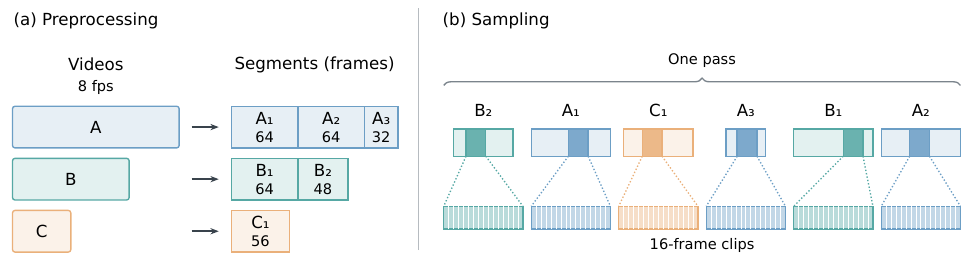}
    \caption{\small\textbf{Video preprocessing and sampling.} (a) The videos of each dataset are resampled to 8 fps and divided into 64-frame (8~s) segments, with the shorter final segment of each video retained. Colors identify different videos, and numbers give the segment lengths in frames. (b) In each pass, every segment is visited once in shuffled order, and each visit samples a 16-frame (2~s) clip with a random starting frame. Dark windows mark the sampled clips.}
    \label{fig:data-sampling}
\end{figure}

\medskip

\noindent\textbf{Robotics fine-tuning data.} To evaluate the pretrained encoders on downstream robotics benchmarks, we first fine-tune them on a mixture of egocentric (first-person) and robot video under the same self-supervised objective (Eq.~\eqref{eq:training-loss}). Our robotics data mixture consists of three datasets. DROID~\citep{khazatsky2024droid} provides single-arm manipulation demonstrations recorded with exterior and wrist cameras. AgiBot World Beta~\citep{contributors2024agibotworldrepo} contains dual-arm manipulation demonstrations. Egocentric-100K~\citep{buildaiegocentric100k2025} consists of first-person recordings of people performing manual work. The fine-tuning mixture also uses 10\% replay from the pretraining corpus, i.e., clips drawn from the pretraining mixture with its original source proportions (Table~\ref{tab:data-mixtures}).

\subsection{Training Protocol}
\label{sec:protocol}

\noindent\textbf{Hyperparameters.} We perform scaling experiments on a ladder of six ViT encoders, ranging from ViT-T with 5.49M parameters to ViT-G with 1,011.1M parameters (Table~\ref{tab:model-family}). We use 16-frame clips sampled at 8 fps, one global view, and six ($V=6$) local views. LeVJEPA reports improved downstream accuracy with more local views, with gains saturating at about ten views~\citep{kuhn2026levjepa}. We therefore choose six local views as a compromise between training speed and downstream performance. We use LeVJEPA's 95\% random token-dropping ratio for patch tokens to reduce the cost of processing all tokens of a clip in the transformer blocks. We select the 16-frame context, a SIGReg weight $\lambda$ of 0.06, and a global batch of 1,024 clips based on ViT-B sweeps on a subset of the pretraining data with short schedules (Appendix~\ref{app:hyperparameters}), and keep all hyperparameters fixed across encoder sizes within each training stage (pretraining or robotics fine-tuning). We find that training remains stable across all encoder sizes without further tuning, suggesting that the modified LeVJEPA recipe we adopt here is robust to increasing model size.

\begin{table}[h]
    \centering
    \small
    \caption{\small Encoder configurations and FLOPs per processed clip used in training, counting only matrix multiplications (patch projection, attention, and MLP). The cost covers all seven views, forward and backward passes, the projector, and SIGReg.}
    \label{tab:model-family}
    \setlength{\tabcolsep}{5pt}
    \renewcommand{\arraystretch}{1.1}
    \begin{tabular}{@{}l
        S[table-format=4.0]
        S[table-format=2.0]
        S[table-format=2.0]
        S[table-format=4.2]
        S[table-format=4.1]@{}}
        \toprule
        Encoder & {Width} & {Depth} & {Heads} & {Parameters (M)} & {GFLOPs/clip} \\
        \midrule
        ViT-T & 192  & 12 & 3  & 5.49   & 15.5   \\
        ViT-S & 384  & 12 & 6  & 21.6   & 52.6   \\
        ViT-B & 768  & 12 & 12 & 85.6   & 191.3  \\
        ViT-L & 1024 & 24 & 16 & 303.1  & 642.2  \\
        ViT-H & 1280 & 32 & 16 & 630.7  & 1316.9 \\
        ViT-G & 1408 & 40 & 16 & 1011.1 & 2096.0 \\
        \bottomrule
    \end{tabular}
\end{table}

\medskip

\noindent\textbf{Optimizer and learning-rate schedule.} Each run uses one node with eight AMD Instinct MI355X GPUs, with bfloat16 mixed precision, see Appendix~\ref{app:production-training} for the full training recipe and Appendix~\ref{app:computing-resources} for compute usage. We use Muon for two-dimensional parameter tensors and AdamW for the remaining parameters. Muon uses Nesterov momentum 0.95, and AdamW uses momentum coefficients $(0.9,0.95)$. In pretraining, Muon and AdamW share a warmup-stable-decay (WSD) schedule with a peak base learning rate of $4\times10^{-4}$, the value found by hyperparameter tuning for AdamW in LeVJEPA~\citep{kuhn2026levjepa}. Following \citet{liu2025muon}, we scale each orthogonalized Muon update by $0.2\sqrt{\max(d_{\mathrm{out}},d_{\mathrm{in}})}$, where $d_{\mathrm{out}}$ and $d_{\mathrm{in}}$ are the matrix's row and column dimensions. This scaling matches the size of the Muon updates to that of AdamW, so that the AdamW learning rate can be used for Muon without retuning. In all production runs, we update an exponential moving average (EMA) of the encoder weights after every optimizer step with decay 0.99, and use the EMA encoder for the test loss and all downstream evaluations.

\medskip

\noindent\textbf{Test loss.} The test loss is the training objective (Eq.~\eqref{eq:training-loss}) of the EMA encoder, computed with fixed SIGReg projection directions and averaged over 40 fixed batches of 1,024 clips drawn with the pretraining sampling weights. The clips come from 2,048 held-out segments per dataset. We evaluate the test loss every 5,000 updates. 
\medskip

\noindent\textbf{Training time.} For each model size, we perform separate runs on different dataset sizes, each trained to convergence, defined as three consecutive test-loss evaluations with relative improvement of at most 0.25\% (for all corpus runs, this occurs within two passes over BVD-V-55M).

\medskip

\noindent\textbf{Fine-tuning learning-rate schedule.} Robotics fine-tuning starts from the pretrained checkpoints after cooldown, using the same hybrid Muon--AdamW optimizer as pretraining, with a learning rate that increases linearly from 0 to $5\times10^{-5}$ over the first 3,000 updates and then decays to 0 at update 100,000 following a cosine schedule.

\subsection{Downstream Evaluation}
\label{sec:downstream-evaluation}
To assess the performance of the pretrained models, we evaluate them on downstream tasks. We evaluate the frozen encoders on benchmarks covering image recognition, video understanding, and robotic manipulation.  For image recognition, we use ImageNet-1K~\citep{deng2009imagenet}, which tests object classification across 1,000 categories, and ImageNet-V2~\citep{recht2019imagenet}, which tests generalization to a new test set built by replicating the original ImageNet data-collection protocol. For video understanding, we use Something-Something v2 (SSv2)~\citep{goyal2017something}, a motion-centric benchmark that requires fine-grained temporal reasoning about hand--object interactions, and K710~\citep{li2022uniformerv2}, which combines Kinetics-400/600/700, an appearance-centric human action recognition benchmark. Finally, for robotic manipulation, we take each encoder both as pretrained and after self-supervised robotics fine-tuning and train a diffusion transformer policy for each on LIBERO demonstrations (Section~\ref{sec:downstream}). We evaluate these policies on 40 language-conditioned tasks from the Spatial, Object, Goal, and Long suites of LIBERO~\citep{liu2023libero} and on LIBERO-Plus~\citep{fei2025liberoplus}, which extends LIBERO with perturbations to camera viewpoint, robot initial state, lighting, and other factors to test policy robustness. See Section~\ref{sec:downstream} for evaluation details.

\section{Scaling Law for Converged LeVJEPA}
\label{sec:scaling}
In this section, we present our main scaling law. We adopt the strategy, widely employed in video pretraining, of training to convergence, since the amount of available data is limited and some data repetition is often needed to obtain checkpoints with good downstream performance.

\subsection{Parametrization}
\label{sec:formalism}

Scaling laws describe the asymptotic behavior of the test loss as the data size $D$ and the model size $N$ increase. A common ansatz for the test loss is $\ell(N, D) - E \asymp N^{-\alpha_N} + D^{-\beta_D}$~\citep{hoffmann2022training}, where $E$ is the loss floor and $\alpha_N$ and $\beta_D$ are the scaling exponents. This form implies that, for large $N$ and $D$, the loss decreases as a power law in both $N$ and $D$ toward the floor $E$, which is commonly attributed to the irreducible entropy of the data. For multi-pass training, relevant to the data-constrained regime, the common regime of video pretraining, a more appropriate parametrization is~\citep{muennighoff2025scalingdataconstrainedlanguagemodels}
\begin{equation}
    \ell(N, D)
      = E + A N_{\mathrm{eff}}^{-\alpha}
        + B D_{\mathrm{eff}}^{-\beta},
    \label{eq:effective-scaling}
\end{equation}
which stipulates that the test loss instead follows a power law in the \emph{effective} model size (effective capacity) $N_\mathrm{eff}$ and the \emph{effective} data size (effective training exposure) $D_\mathrm{eff}$. Here, $A$ and $B$ are positive coefficients of the model- and data-size terms, and $\alpha$ and $\beta$ are the corresponding scaling exponents, which need not equal $\alpha_N$ and $\beta_D$ for training on fresh data.  We fit this scaling law to our LeVJEPA experiments, in which $N$ is the number of encoder parameters and $D$ is the size of the training corpus. In our setting, $E > 0$ is a loss floor that arises at least in part from the SIGReg term, which has a strictly positive expectation on any finite batch even when the embeddings are independent samples from the target isotropic Gaussian, due to fluctuations in the empirical characteristic function (Appendix~\ref{app:loss-floor}). Since our training data are a mixture of datasets of very different sizes sampled with fixed weights (Table~\ref{tab:data-mixtures}), in which the smaller datasets are repeated many times before the largest completes its first pass, we fit all parameters jointly and, unlike \citet{muennighoff2025scalingdataconstrainedlanguagemodels}, do not tie any of them to a particular pass, as we describe below.

\medskip

\noindent\textbf{Compute model.} We model the training compute as follows. The LeVJEPA loss is defined per clip (16 consecutive frames, 2~s at 8~fps), so we count training data in clips. After $k$ updates with a batch size of 1,024 clips, the total number of clip draws is $T=1024k$, so the total compute consumed in training an encoder with $N$ parameters is $C=F(N)\,T$, where $F(N)$ is the matrix-multiplication FLOP count per processed clip, which has three contributions (Appendix~\ref{app:flop_count}). The dominant part comes from the matrix multiplications in the transformer blocks, which cost about 6 FLOPs per parameter per token (2 in the forward pass and 4 in the backward pass) and therefore scale linearly in $N$. The patch projection acts on all patches of the clip before token dropping, and its cost grows linearly with the encoder width $d$, i.e., roughly as $N^{1/2}$, since $N\propto d^2$ at fixed depth. The remaining costs, from the parameter-free matrix multiplications in attention ($QK^\top$ and the product of the softmax attention weights with $V$), the projector, and SIGReg, also scale sublinearly in $N$. Because the patch projection acts on all patches while the transformer blocks act on only 5\% of them, the subleading terms are not negligible for sufficiently small encoders. The contribution proportional to $N$ accounts for 69\% of the cost for ViT-T and 98\% for ViT-G. To account for all contributions, we fit a power law to the per-clip FLOP counts of the six encoders in our scaling ladder (Table~\ref{tab:model-family}), computed from the three contributions above,
\begin{equation}
    F(N)\simeq\kappa N^q
    =2.30\times10^{11}\left(\frac{N}{10^{8}}\right)^{0.942}\ \text{FLOPs per clip},
    \label{eq:flop-fit}
\end{equation}
which deviates from these counts by 2.79\% on average. The exponent $q=0.942$ is below 1 because the subleading costs grow more slowly than $N$, so their share of the total decreases with model size. For encoders much larger than ViT-G, a fit of the same form would give $q$ closer to 1.

\medskip

\noindent\textbf{Effective data size.}  Following \citet{muennighoff2025scalingdataconstrainedlanguagemodels}, we discount later passes over the data, reflecting that repeated visits to previously seen video segments yield diminishing reductions in the test loss compared with visits to fresh segments. Our pretraining data are a mixture of datasets with fixed sampling weights (Table~\ref{tab:data-mixtures}), so by the end of one pass over BVD the other datasets have already gone through multiple passes (8.3 for PE Video, 11.0 for K710, and 44.5 for SSv2). We therefore track training progress separately for each source.  For each data source $s$, let $M_s$ be the number of available video segments and $T_s$ the cumulative number of clips drawn from it during training (so $D=\sum_s M_s$ is the total corpus size and $T=\sum_s T_s$ is the total number of clip draws). We define $e_s=T_s/M_s$ as the training progress in passes for source $s$ and $r_s=\max(e_s-1,0)$ as the number of additional passes beyond the first. The effective data is then
\begin{equation}
    D_{\mathrm{eff}}=\sum_s M_s\left[\min(e_s,1)
       +\tau_D\left(1-e^{-r_s/\tau_D}\right)\right],
\end{equation}
where $\tau_D>0$ is a fitted data decay parameter, which we take to be the same for all sources. The first term, $\min(e_s,1)$, counts the first pass with full weight, and the second term, $\tau_D(1-e^{-r_s/\tau_D})$, counts later passes with exponentially decreasing weight. A larger $\tau_D$ therefore means that repeated data retain more of their value. Before any source completes its first pass, $D_{\rm eff}=T$, due to the one-to-one correspondence between segments visited and clips drawn. With extensive repetition at fixed corpus size, $D_{\rm eff}\rightarrow(1+\tau_D)D$.

\medskip

\noindent\textbf{Effective model size.} In the standard scaling law $\ell(N, D) - E \asymp N^{-\alpha_N} + D^{-\beta_D}$~\citep{hoffmann2022training} for training on fresh data, the model- and data-size terms are uncoupled and additive, so the loss reduction from increasing model size does not depend on the amount of data. When unique data are limited, however, a sufficiently large model has more capacity than the unique data can make use of. Additional parameters still reduce the loss, but by less than the additive law predicts, because the limited amount of unique data seen restricts what the extra capacity can learn, so that the benefit of model size becomes a function of the amount of unique data. Let $S_{\mathrm{seen}}=\sum_s\min(T_s,M_s)$ be the number of distinct segments visited during training. (By construction, $S_{\mathrm{seen}}\leq D$, as $D$ counts all available segments, while $S_{\mathrm{seen}}$ counts only those visited so far.) We define the reference capacity $K(S_{\mathrm{seen}})$ as the compute-optimal model size for a training data size equal to $S_{\mathrm{seen}}$, obtained by minimizing $E+AN^{-\alpha}+BT^{-\beta}$, i.e., Eq.~\eqref{eq:effective-scaling} with $N_{\mathrm{eff}}=N$ and $D_{\mathrm{eff}}=T$, over $N$ under a fixed compute budget $C=\kappa N^qT$. Let the baseline capacity $N_b$ be the smaller of $N$ and $K$, and let $r_N$ be the excess of $N$ over $N_b$ in units of $N_b$. With a fitted model decay parameter $\tau_N>0$, we model the effective capacity as
\begin{equation}
\begin{aligned}
    &K(S_{\mathrm{seen}})
      =\left(\frac{\alpha A}{q\beta B}\right)^{1/\alpha}
         S_{\mathrm{seen}}^{\beta/\alpha},\\
    &N_b=\min\{N,K(S_{\mathrm{seen}})\},\qquad
    r_N=N/N_b-1,\\
    &N_{\mathrm{eff}}
      =N_b\left[1+\tau_N\left(1-e^{-r_N/\tau_N}\right)\right].
\end{aligned}
\label{eq:effective-capacity}
\end{equation}
For $N\leq K$, $N_{\mathrm{eff}}=N$. For $N>K$, additional parameters have diminishing returns, with $N_{\mathrm{eff}}\simeq N$ for small $r_N/\tau_N$, and $N_{\mathrm{eff}}$ approaching $(1+\tau_N)K$ as $N$ grows at fixed $S_{\mathrm{seen}}$. See Appendix~\ref{app:effective-scaling} for details.

\medskip

The data- and model-size parameters we introduce follow a parallel structure. For both, we compare a ``bare'' size, $D$ or $N$, with a usage size, $T$ or $K$, to infer an effective size, $D_\mathrm{eff}$ or $N_\mathrm{eff}$, in which the smaller counts with full weight and the excess of the larger is downweighted by an exponentially decreasing weight, set by the decay scales $\tau_D$ or $\tau_N$. Table~\ref{tab:effective-parallel} summarizes our notation and compares the data and model sides.

\begin{table}[htb]
    \centering
    \small
    \caption{\small Summary of the data- and model-size definitions.}
    \label{tab:effective-parallel}
    \setlength{\tabcolsep}{5pt}
    \renewcommand{\arraystretch}{1.3}
    \begin{tabular}{@{}l>{\raggedright\arraybackslash}p{0.38\linewidth}>{\raggedright\arraybackslash}p{0.38\linewidth}@{}}
        \toprule
        & Data & Model \\
        \midrule
        Bare size
            & $D=\sum_s M_s$, number of unique video segments
            & $N$, number of encoder parameters \\
        Usage
            & $T=\sum_s T_s$, number of clip draws, including repeated visits
            & $K(S_{\mathrm{seen}})$, reference capacity, the number of parameters the unique data seen can make use of \\
        Effective size
            & $D_{\mathrm{eff}}$
            & $N_{\mathrm{eff}}$ \\
        Decay parameter
            & $\tau_D$
            & $\tau_N$ \\
        Full weight
            & $D_{\mathrm{eff}}=T$ while $T_s\leq M_s$ for every source
            & $N_{\mathrm{eff}}=N$ for $N\leq K$ \\
        Saturation
            & $D_{\mathrm{eff}}\rightarrow(1+\tau_D)D$ under extensive repetition
            & $N_{\mathrm{eff}}\rightarrow(1+\tau_N)K$ as $N$ grows at fixed $S_{\mathrm{seen}}$ \\
        \bottomrule
    \end{tabular}
\end{table}

\subsection{Empirical Procedure}
\label{sec:results}\label{sec:scaling_run}

In this section, we describe the training runs used to fit the scaling law of Eq.~\eqref{eq:effective-scaling} and the fitting procedure used to obtain  our main scaling law.

\medskip

\noindent\textbf{Scaling ladders.} To fit Eq.~\eqref{eq:effective-scaling}, we run experiments along two scaling ladders, one of increasing model size and one of increasing data size. On the model side, we train six encoder sizes, ViT-T/S/B/L/H/G, ranging from 5.49M to 1,011.1M parameters, on the full corpus. For data scaling, we train ViT-B on fractions $1/128,1/64,\ldots,1/2$ of the corpus and ViT-H on fractions $1/64,1/32,\ldots,1/4$, taking the same fraction of every source, so that, e.g., $1/2$ of the corpus keeps $1/2$ of each dataset. We evaluate the test loss (the training objective of the EMA encoder on held-out segments) every 5,000 updates and train all runs to convergence, as described in Section~\ref{sec:protocol}.

\medskip

\noindent\textbf{Fitting procedure.} Similar to \citet{kaplan2020scaling}, we fit the scaling law using multiple checkpoints per run, namely all checkpoints in the constant-learning-rate phase up to convergence.\footnote{\citet{hoffmann2022training} avoid this procedure because, under a cosine schedule as used in their work, the loss at an intermediate checkpoint is not the final loss of a run whose schedule ends at that point, which biases the fit. We do not use a cosine schedule.  Because the learning rate is constant over our checkpoints, the test loss at each checkpoint matches the final test loss of a constant-learning-rate run stopped at that point. \citet{hagele2024scaling} use this property to fit scaling laws from fewer runs.} Using several checkpoints allows us to resolve the dependence of the loss on the amount of training data within each run.  For the data- and model-limiting scaling law plots, we use, for each value of $N$ or $D$, the lowest test loss among these checkpoints. We jointly fit the seven parameters $E$, $A$, $\alpha$, $B$, $\beta$, $\tau_D$, and $\tau_N$.  The compute exponent $q=0.942$ is held fixed at its value estimated from FLOP counts (Eq.~\eqref{eq:flop-fit}). Since checkpoints within the same run are strongly correlated, the number of independent data points in the fit is close to the number of runs rather than the number of checkpoints.  We therefore weight each run equally in the fit. For run $j$ with $m_j$ checkpoints, let $\ell_{j,i}$ be the measured test loss at checkpoint $i$ and $\widehat{\ell}_{j,i}$ the prediction from Eq.~\eqref{eq:effective-scaling}. Following the parametric fitting approach of \citet{hoffmann2022training}, we apply a Huber penalty to the difference between predicted and measured log loss:
\begin{equation}
    \min_{E,A,\alpha,B,\beta,\tau_D,\tau_N}
    \sum_{j=1}^{18}\frac{1}{m_j}
    \sum_{i=1}^{m_j}
    H_{\delta}\!\left(
        \log\widehat{\ell}_{j,i}-\log\ell_{j,i}
    \right),
    \qquad \delta=10^{-3}.
    \label{eq:scaling-fit-objective}
\end{equation}
The factor $1/m_j$ gives each run equal total weight, regardless of its number of checkpoints. The logarithm makes the residual approximately a relative error, while the Huber penalty limits the influence of large residuals. See Appendix~\ref{app:log-huber-fit} for details of the numerical fitting procedure.

\medskip

\subsection{Main Scaling Law}

\begin{figure}[t]
    \centering
    \includegraphics[width=\linewidth]{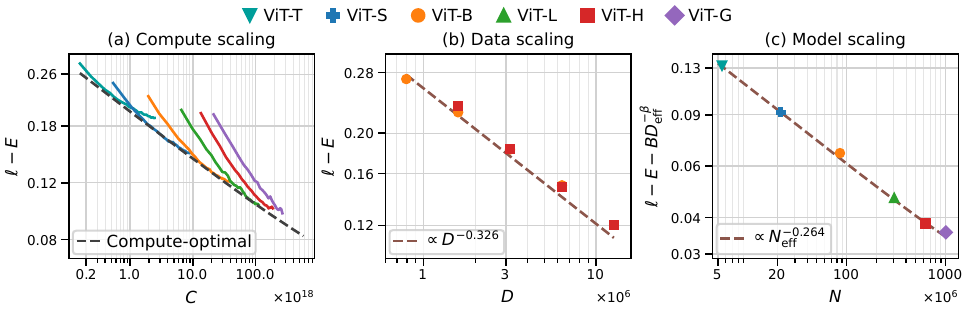}
    \caption{\small\textbf{Scaling laws for LeVJEPA.}
(a) Solid curves show test loss $\ell-E$ along full-corpus runs. The dashed curve shows the compute-optimal test loss predicted by the scaling law. (b) Points show the test loss from ViT-B and ViT-H data-subset runs. The dashed line shows the data-limited prediction. (c) Points show the lowest full-corpus test losses after subtracting the
fitted loss floor and data term. The dashed curve shows the fitted model term
$A N_{\mathrm{eff}}^{-0.264}$ as a function of raw encoder size $N$.
    }
    \label{fig:scaling-overview}
\end{figure}

Performing the numerical fit, we obtain the empirical scaling law
\begin{equation}
  {\setlength{\fboxsep}{7pt}%
  \colorbox{blue!5}{$\displaystyle
    \widehat{\ell}(N,D)
      = 0.110 + 7.969\,N_{\mathrm{eff}}^{-0.264}
              + 25.483\,D_{\mathrm{eff}}^{-0.326}\,,$}}
  \label{eq:fitted-scaling}
\end{equation}
with $\tau_D\simeq6.374$ and $\tau_N\simeq64.03$. Here $N_{\mathrm{eff}}$ is measured in parameters and $D_{\mathrm{eff}}$ in clips (as each visit to a video segment draws one clip). Figure~\ref{fig:scaling-overview} compares the measured reducible test loss $\ell-E$ with the compute, data, and model-size scaling predicted by Eq.~\eqref{eq:fitted-scaling}. In panel (a), each solid curve is the test-loss trajectory of one full-corpus run as a function of its cumulative training compute $C=F(N)\,T$. The dashed curve is the compute-optimal reducible loss $\widehat{\ell}_{\rm opt}(C)-E$ predicted by Eq.~\eqref{eq:fitted-scaling} for the full corpus, obtained by numerically minimizing the predicted loss over the model size $N$ at each compute budget $C$, with the number of clip draws given by $T=C/(\kappa N^q)$. For training on fresh data this curve would be a power law, $\widehat{\ell}_{\rm opt}-E\propto C^{-\gamma}$ with $\gamma=\alpha\beta/(\alpha+q\beta)\simeq0.151$. On a finite corpus repeated data are discounted and the curve is not a power law. Its local exponent, $\gamma_{\rm loc}(C)\equiv-\mathrm{d}\log(\widehat{\ell}_{\rm opt}-E)/\mathrm{d}\log C$, is (Appendix~\ref{app:compute-optimal-derivation})
\begin{equation}
    \gamma_{\rm loc}(C)\simeq\frac{\alpha\beta\,\eta_D}{\alpha+q\beta\,\eta_D},
    \qquad
    \eta_D\equiv\frac{\partial\log D_{\rm eff}}{\partial\log T}\leq1.
    \label{eq:local-exponent}
\end{equation}
It decreases with compute, from $\simeq0.150$ at $C\simeq0.2$~EFLOPs to $\simeq0.128$ at $C\simeq300$~EFLOPs, and the average slope of the curve on logarithmic axes over this range is $-0.143$.  In panel (b), each point is the lowest test loss of a ViT-B or ViT-H data-subset run, plotted against the corpus size $D$. We show the runs in the data-limited regime, ViT-B at fractions $1/128$ to $1/16$ and ViT-H at $1/64$ to $1/8$, in which the corpus is repeated many times and the encoder is much larger than the reference capacity $K$. In this regime $D_{\rm eff}\to(1+\tau_D)D$ and $N_{\rm eff}\to(1+\tau_N)K$ with $K\propto D^{\beta/\alpha}$, so that both terms of Eq.~\eqref{eq:fitted-scaling} scale as $D^{-\beta}$ and the law reduces to $\widehat{\ell}_\infty(D)-E=B\,[(1+\tau_D)^{-\beta}+(q\beta/\alpha)(1+\tau_N)^{-\alpha}]\,D^{-\beta}\simeq23.1\,D^{-0.326}$, shown as the dashed line. In panel (c), each point is the lowest test loss of a full-corpus run after subtracting the fitted data term $BD_{\rm eff}^{-\beta}$ in addition to $E$, plotted against the encoder size $N$. The dashed curve is the fitted model term $AN_{\rm eff}^{-\alpha}$ with $\alpha\simeq0.264$, which equals $AN^{-\alpha}$ for $N\leq K$ and lies above it by up to 3.6\% for the larger encoders due to the capacity correction. ViT-G lies 3.56\% above this curve, corresponding to 0.59\% of its total test loss.

\medskip

\begin{figure}[h]
    \centering
    \includegraphics[width=0.48\columnwidth]{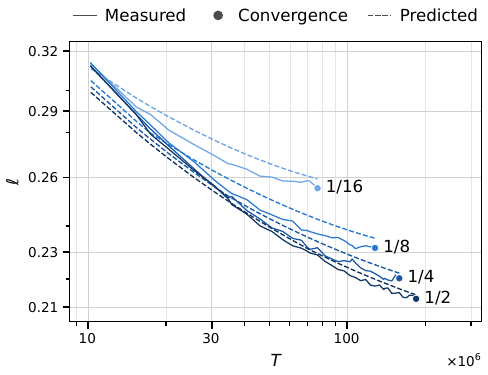}
    \caption{\small\textbf{Test loss of the held-out ViT-L runs.} Solid curves show the measured test loss $\ell$ as a function of the number of clip draws $T$ for the four ViT-L runs held out from the fit, each labeled by the fraction of the corpus on which it is trained. Dashed curves show the predictions of the fitted scaling law (Eq.~\eqref{eq:fitted-scaling}), and circles mark the converged checkpoint of each run.}
    \label{fig:prospective-prediction}
\end{figure}

\noindent\textbf{Out-of-sample validation.} To validate the scaling law, we compare its predictions with four ViT-L runs that are held out from the fit, trained on fractions $1/16$, $1/8$, $1/4$, and $1/2$ of the corpus.\footnote{Our scaling law was fitted using the full-corpus ViT-L run and the data-subset runs of ViT-B and ViT-H, but none of the data-subset runs of ViT-L.}  For each held-out run, we evaluate Eq.~\eqref{eq:fitted-scaling} at its corresponding model size, its corpus, and the number of clip draws $T$ of each checkpoint, without using any measurement for that run. Figure~\ref{fig:prospective-prediction} shows the measured and predicted test-loss trajectories, with the converged checkpoint of each run marked by a circle. This enables us to assess the quality of our scaling law both along the training trajectory and at convergence. Over all test-loss evaluations of the four held-out runs, the fitted law gives a mean absolute percentage error (MAPE) of 1.31\%, with a maximum error of 4.19\%, and at the converged checkpoints the error is 1.16\%.  The largest errors occur at early checkpoints, $T\lesssim2\times10^7$, and the agreement becomes better near convergence (which occurs between $7.68\times10^7$ and $1.84\times10^8$ clip
draws), indicating that the scaling law has predictive power at our stopping criterion of convergence, likely because most checkpoints of each run used in the fit lie close to convergence (Appendix~\ref{app:pretraining-loss-trajectories}).  The held-out ViT-L runs lie within the range of model sizes covered by the fit. To test in addition how sensitively the scaling law depends on each run used in the fit, we perform a leave-one-run-out validation, in which we remove each of the 18 fitting runs in turn, refit all seven parameters to the remaining 17 runs with the same objective (Eq.~\eqref{eq:scaling-fit-objective}), and evaluate the refitted law on the checkpoints of the removed run. For the runs at the ends of the two scaling ladders, this requires an extrapolation in model size or data size. Averaged over the 18 removed runs, the MAPE is 1.75\%, and the largest MAPE of a single run is 4.07\% for ViT-H trained on $1/64$ of the corpus, comparable to the errors on the held-out ViT-L runs, which shows that the fitted law does not depend sensitively on any single run.

\medskip

\noindent\textbf{Remarks.} A few comments regarding Eq.~\eqref{eq:fitted-scaling} for LeVJEPA are in order. First, the existence of a scaling law describing all runs shows that LeVJEPA training remains stable across encoder sizes, making it a suitable recipe for vision pretraining at scale, which we hope will stimulate further investment in scaling it. Second, its fitted parameters reveal how it scales. The fitted exponents are $\alpha\simeq0.264$ and $\beta\simeq0.326$. For the purpose of understanding the meaning of these exponents, recall that  $\alpha\simeq0.34$ and $\beta\simeq0.28$ in \citet{hoffmann2022training} (which studies language, a different capability from vision, the focus of this work). In contrast, here $\alpha<\beta$, which means the loss decreases faster with data than with model size, suggesting that latent prediction models such as LeVJEPA are well equipped to learn from fewer samples.  This is likely because the encoding map of LeVJEPA effectively learns multiple data points from fewer representations, so that its expected coverage of the data~\citep{sous2026asymmetric} grows faster than the amount of data seen. The coefficients $A$ and $B$ set the relative size of the model and data terms, which are comparable, $AN_{\rm eff}^{-\alpha}\simeq0.0611$ and $BD_{\rm eff}^{-\beta}\simeq0.0631$ at $N_{\rm eff}=D_{\rm eff}=10^8$. The two decay parameters, $\tau_D\simeq6.374$ and $\tau_N\simeq64.03$, set the discounting rate of repeated data and excess model capacity, with larger values corresponding to weaker discounting. With $\tau_D\simeq6.37$, the second pass adds approximately $0.93M_s$ to the effective data, and the weight per pass falls to $e^{-1}\approx0.37$ after around 7.4 total passes. The larger value of $\tau_N$ gives a weak correction for moderate excess capacity.\footnote{A possible reason for the weak per-parameter penalty is that each visit to a segment draws a new 16-frame window, new crops and augmentations, and a new random token mask, so the model rarely sees the same token sequence twice, which limits memorization. This randomness does not make repeated visits equivalent to fresh data: the strong data discount shows that new views of the same segment carry largely redundant information.} At fixed $S_{\rm seen}$, a model with $N=2K$ has $N_{\rm eff}\simeq1.99K$ (Eq.~\eqref{eq:effective-capacity}), nearly its full size. The correction becomes substantial only for $N\gg K$, as $N_{\rm eff}$ saturates at $(1+\tau_N)K$.

\subsection{Compute-Optimal Allocation}
\label{compute-optimal-allocation}

In this section, we use the fitted scaling law of Eq.~\eqref{eq:fitted-scaling} to determine how a fixed compute budget $C=\kappa N^qT$ should be divided between the model size $N$ and the number of clip draws $T$.  At fixed $C$, a choice of $N$ sets the number of clip draws to $T=C/(\kappa N^q)$, i.e., a larger encoder is trained on fewer clip draws. The number of clip draws in turn determines the progress of each source through its passes, and hence $D_{\rm eff}$ and $N_{\rm eff}$. At fixed compute, the predicted test loss is therefore a function of the model size alone,
\begin{equation}
    \Phi(N,C)
    \equiv \widehat{\ell}
    \left(N,\frac{C}{\kappa N^q}\right),
    \label{eq:loss-compute-coordinates}
\end{equation}
where $\widehat{\ell}(N,T)$ denotes Eq.~\eqref{eq:fitted-scaling} evaluated on the full corpus after $T$ clip draws. Following the parametric approach of \citet{hoffmann2022training}, we minimize $\Phi$ over $N$ at each compute budget to obtain the compute-optimal model size, the corresponding number of clip draws, and the compute-optimal loss,
\begin{equation}
    \begin{aligned}
        N_{\rm opt}(C)
          &=\underset{N>0}{\arg\min}\,\Phi(N,C),\\
        T_{\rm opt}(C)
          &=\frac{C}{\kappa N_{\rm opt}(C)^q},\\
        \widehat{\ell}_{\rm opt}(C)
          &=\Phi(N_{\rm opt}(C),C).
    \end{aligned}
    \label{eq:compute-optimal-allocation}
\end{equation}
We perform this minimization numerically, since on a finite corpus it has no closed-form solution, due to the exponential discounting of repeated draws in $D_{\rm eff}$. The loss $\widehat{\ell}_{\rm opt}(C)$ is the dashed curve of Figure~\ref{fig:scaling-overview}(a).

\begin{figure}[h]
    \centering
    \includegraphics[width=\linewidth]{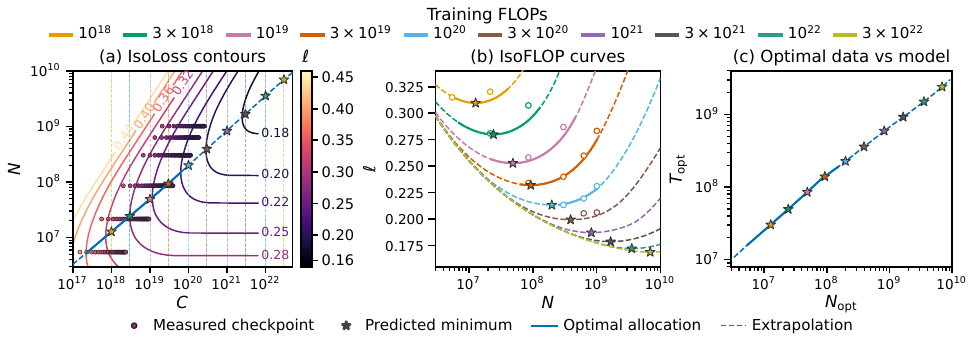}
    \caption{\small\textbf{Compute-optimal allocation on the full corpus.} (a) Contours of the predicted test loss $\Phi(N,C)$ (Eq.~\eqref{eq:loss-compute-coordinates}) as a function of the training compute $C$ and the model size $N$. The blue line is the compute-optimal model size $N_{\rm opt}(C)$, i.e., the model size that reaches a given test loss with the least compute. (b) Predicted test loss as a function of the model size at fixed compute budgets. Stars mark the minima, and circles show the measured test losses. (c) Compute-optimal number of clip draws $T_{\rm opt}$ against the compute-optimal model size $N_{\rm opt}$ as the compute budget increases. The slope changes at the end of the first pass over BVD-V-55M.}
    \label{fig:compute-optimal-fixed-corpus}
\end{figure}

Figure~\ref{fig:compute-optimal-fixed-corpus} shows the resulting allocation. In panel (a), we show contours of the predicted loss $\Phi(N,C)$ as a function of compute and model size. The blue line is the compute-optimal model size $N_{\rm opt}(C)$, which passes through the point of smallest $C$ on each contour, i.e., it indicates the model size that reaches a given test loss with the least compute. In panel (b), each curve is the predicted loss as a function of model size at one fixed compute budget, i.e., a slice of panel (a) at fixed $C$ (an IsoFLOP curve in the terminology of \citet{hoffmann2022training}), with its minimum marked by a star. In panel (c), we plot the compute-optimal number of clip draws $T_{\rm opt}$ against the compute-optimal model size $N_{\rm opt}$ as the compute budget increases. The slope of this curve on logarithmic axes, $\mathrm{d}\log T_{\rm opt}/\mathrm{d}\log N_{\rm opt}$, decreases from 0.845 to 0.615 at $T_{\rm opt}\simeq1.39\times10^8$ clip draws, which corresponds to the end of the first pass over BVD. At this point every segment of the corpus has been visited, and each further draw revisits a previously seen segment and adds to $D_{\rm eff}$ with an exponentially decreasing weight. Additional clip draws therefore yield a smaller reduction in the predicted loss, and the optimum allocates a larger share of additional compute to model size. The slope remains below 1 on both sides of this point, i.e., the compute-optimal number of clip draws grows sublinearly with the compute-optimal model size. This is in contrast to established empirical scaling laws in the literature, in which the amount of training data grows approximately linearly with model size on fresh data~\citep{hoffmann2022training}, and faster than model size in the data-constrained regime, where additional compute is allocated preferentially to more passes over the data~\citep{muennighoff2025scalingdataconstrainedlanguagemodels}.

\section{Test Loss Tracks Downstream Performance Across Scale}
\label{sec:downstream}
\label{sec:transfer}

In the previous section, we showed that the test loss of LeVJEPA scales predictably with model size, training data, and compute. While a power-law decrease of the loss with increasing scale is promising, it would be less informative if the lower loss did not translate to improved downstream performance. In language models, where scaling laws were first established, the held-out pretraining loss predicts the error averaged over a suite of downstream tasks~\citep{gadre2024language}, but prediction for individual tasks is hard, with only a minority of tasks improving predictably with the loss~\citep{lourie2025scaling}. Here, we find that the LeVJEPA test loss correlates strongly with performance on each of the three tasks we consider individually, namely image recognition (ImageNet-1K), video understanding (SSv2), and robotic manipulation (LIBERO), with Pearson's $|r|$ between $0.87$ and $0.99$.

\medskip

\noindent\textbf{Evaluation setup.}  We restrict downstream evaluation to ViT-S through ViT-G because the 5.49M-parameter ViT-T is expected to have limited capacity to learn useful representations. We evaluate the final pretrained checkpoints on the benchmarks introduced in Section~\ref{sec:downstream-evaluation}. For ImageNet-1K, SSv2, and K710, we train attentive probes on the frozen encoders~\citep{assran2025vjepa2}. On ImageNet-1K, we also fine-tune the encoder and attentive probe jointly on labeled images for 50 epochs. For robotics, we compare the encoders before and after self-supervised robotics fine-tuning (Section~\ref{sec:protocol}). We freeze each encoder and train a separate 12-block diffusion transformer policy on LIBERO demonstrations using conditional flow matching~\citep{lipman2022flow}. The policy takes visual features, task instructions, and robot state as input. We evaluate both sets of policies on LIBERO and LIBERO-Plus. Probe and policy widths match the corresponding encoder width. See Appendix~\ref{app:downstream-evaluation} for details.

\medskip

\begin{figure}[!htb]
    \centering
    \includegraphics[width=\linewidth]{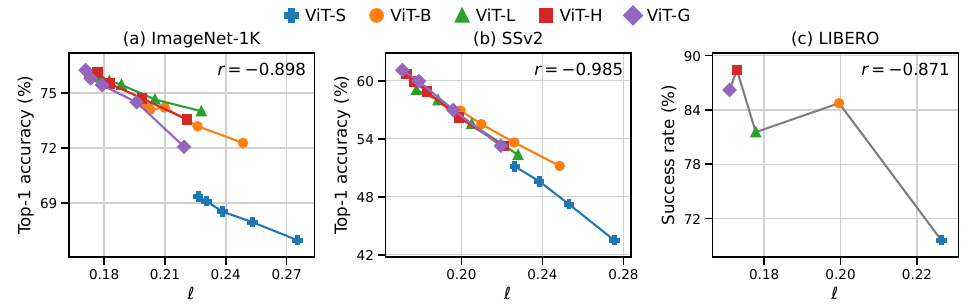}
    \caption{\small\textbf{Downstream performance improves with decreasing test loss.} (a) ImageNet-1K accuracy, (b) SSv2 accuracy, and (c) LIBERO success rate against the measured test loss $\ell$. In (a,b), each point is a checkpoint of a full-corpus run, taken after a cooldown from that checkpoint, and colored lines connect the checkpoints of the same encoder. In (c), each point is the final checkpoint of one encoder, and the gray line connects the five encoders. Pearson's $r$ is computed over all points of each panel.}

    \label{fig:downstream-loss}
\end{figure}

\noindent\textbf{Test loss as a signal of downstream performance.} To test whether a lower test loss translates to better downstream performance, we evaluate, in addition to the final checkpoints, intermediate checkpoints of the full-corpus runs on ImageNet-1K and SSv2. For each of the five encoders, we branch from the run at $0.25$, $0.5$, $1$, $1.5$, and $2$ passes over BVD and linearly decay the learning rate to zero over an additional 10\% of the updates completed at that point. Each point in Figure~\ref{fig:downstream-loss}(a,b) pairs the measured test loss $\ell$ of a cooled checkpoint with its downstream accuracy, and for LIBERO, in panel (c), we use the five final checkpoints only. We find a strong correlation between the test loss and downstream performance on each task, with Pearson's $r=-0.898$ for ImageNet-1K accuracy, $-0.985$ for SSv2 accuracy, and $-0.871$ for the LIBERO success rate. This suggests that the test loss is a useful indicator of downstream performance, available before costly downstream evaluation. Since our scaling law predicts the test loss for a given model size, dataset size, and compute budget, it can thus help identify promising training configurations for downstream tasks.

\medskip

\begin{figure}[t]
    \centering
    \includegraphics[width=\linewidth]{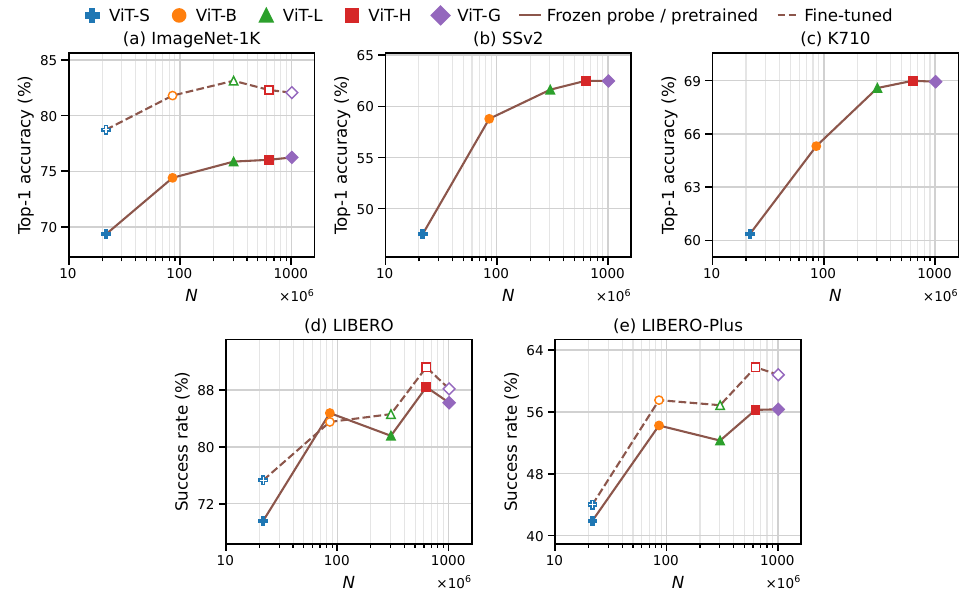}
    \caption{\small\textbf{Downstream performance generally improves with encoder size.} (a) ImageNet-1K accuracy, (b) SSv2 accuracy, (c) K710 accuracy, (d) LIBERO success rate, and (e) LIBERO-Plus success rate against the encoder size. Solid lines with filled markers show the results for the frozen pretrained encoders. Dashed lines with hollow markers show the results after supervised fine-tuning on ImageNet-1K in (a) and after self-supervised robotics fine-tuning in (d,e).}
    \label{fig:downstream-scale}
\end{figure}

\noindent\textbf{Downstream performance scales with encoder size.} For all evaluations, we find that larger encoders generally perform better across all tasks (Figure~\ref{fig:downstream-scale}), with strong gains from ViT-S to ViT-L and smaller gains thereafter. 
On ImageNet-1K, end-to-end fine-tuning improves the top-1 accuracy by 5.8--9.4 percentage points across the five encoder sizes (Figure~\ref{fig:downstream-scale}(a)), with the largest gain for ViT-S and the highest fine-tuned accuracy, 83.1\%, for ViT-L. Additional benchmarks reported in Appendix~\ref{app:downstream-evaluation} show the same trend, with performance peaking at ViT-L or ViT-H. Self-supervised robotics fine-tuning improves the success rate on LIBERO-Plus at all five encoder sizes and on standard LIBERO at four of the five (Figure~\ref{fig:downstream-scale}(d,e)). For ViT-H, it raises the LIBERO and LIBERO-Plus success rates by 2.8 and 5.5 percentage points, to 91.2\% and 61.8\%, respectively. These gains at fixed encoder and policy sizes show that further self-supervised fine-tuning of the encoder can improve manipulation performance and robustness to perturbations. A plausible reason for the smaller gains beyond ViT-L is that training on our corpus becomes data-limited for the larger encoders. According to the fitted scaling law (Eq.~\eqref{eq:fitted-scaling}), at the end of full-corpus training the model-size term $AN_{\rm eff}^{-\alpha}$ falls below the data term $BD_{\rm eff}^{-\beta}\simeq0.048$ at about ViT-L (0.092 for ViT-S, 0.046 for ViT-L, and 0.034 for ViT-G), so that a further increase of the encoder size reduces only the smaller of the two terms of the reducible test loss, which the downstream performance tracks. This suggests that a larger pretraining corpus is needed for the larger encoders to yield further downstream improvement.

\section{Scaling Law for ``One-Pass'' LeVJEPA}
\label{sec:one-pass}

The scaling law of Section~\ref{sec:scaling} describes LeVJEPA trained to convergence on a fixed corpus, which requires repeated passes over the data. In this section, we consider the opposite regime of abundant data, which is relevant if well-curated video data become readily available and inexpensive to store in the future, so that every training clip can be drawn from a segment that has not been visited before. Given that the test loss decreases predictably with scale (Section~\ref{sec:scaling}) and that a lower test loss translates to improved downstream performance (Section~\ref{sec:downstream}), in this regime it may be preferable to train for a single pass over the data and to allocate the compute otherwise spent on repeated passes to fresh data and larger encoders, as is standard in the pretraining of large language models, for which scaling laws were established on fresh data~\citep{hoffmann2022training}.

We cannot realize this regime with LeVJEPA and the currently available data. Because individual datasets cover a limited range of content, video pretraining commonly relies on a mixture of datasets to increase the diversity of the training data and improve the learned capabilities (Section~\ref{sec:data}). Restricting training to the largest dataset, BVD-V-55M, would allow a pass over fresh data, but at the expense of this diversity. The datasets of our mixture also differ widely in size, e.g., BVD-V-55M contains about 1,000 times more hours of video than SSv2 (Table~\ref{tab:data-mixtures}), so that sampling in proportion to size, although it would keep the first pass over the corpus free of repeated data, would leave the smaller datasets almost unseen, with SSv2 receiving 0.15\% of the clip draws instead of 5\%. With the fixed sampling weights we use, the smaller datasets complete their first pass early in training, SSv2 after about $3.13\times10^{6}$ clip draws, so no checkpoint of any run is free of repeated data. We therefore choose to study the scaling law over one ``nominal'' pass over the corpus, defined as training up to the end of the first pass over BVD-V-55M, which contains 96\% of the video hours of the corpus and receives 70\% of the clip draws (for the data-subset runs, up to the end of the first pass over the corresponding BVD subset). By the end of a nominal pass, every segment of the corpus has been visited at least once, while PE Video, K710, and SSv2 have completed 8.3, 11.0, and 44.5 passes, respectively, so that about 27\% of the clip draws are repeated visits. Our aim in deriving the scaling law over a nominal pass is to motivate its use in video pretraining as practitioners scale models, with data diverse enough to enable strong downstream performance. 

\subsection{Nominal-Pass Scaling Law}
\label{sec:one-pass-fits}

\noindent\textbf{Nominal-pass fit.} We fit the scaling law using only the checkpoints of the fitting runs that lie within the nominal pass, from the end of warmup to the end of the first pass over BVD. This corresponds to 174 checkpoints from 10 of the 18 fitting runs. Because the smaller datasets are repeated within the nominal pass, we retain the parametrization of Eq.~\eqref{eq:effective-scaling} with all seven parameters and the objective of Eq.~\eqref{eq:scaling-fit-objective}. We obtain the one-nominal-pass scaling law
\begin{equation}
    \widehat{\ell}_{\rm 1p}(N,D)
      = 0.134
        + 6.480\,N_{\mathrm{eff}}^{-0.251}
        + 526.5\,D_{\mathrm{eff}}^{-0.514},
    \label{eq:first-pass-fit}
\end{equation}
with $\tau_D\simeq31.7$ and $\tau_N\simeq2957$. Both decay parameters are much larger than those of the main law ($\tau_D\simeq6.37$ and $\tau_N\simeq64.0$). With $\tau_N\simeq2957$, the capacity correction is small, changing the predicted loss by at most about 1.3\%, and with $\tau_D\simeq31.7$, the repeated visits to the smaller datasets are discounted only weakly. At the end of the nominal pass, $D_{\rm eff}\simeq0.95\,T$, i.e., the effective data size is within 5\% of the number of clip draws, compared with $0.86\,T$ for the decay parameter of the main law and $0.73\,T$ if repeated visits were fully discounted ($\tau_D\rightarrow0$). This scaling law is therefore close in form to a one-pass scaling law on fully fresh data in the variables $N$ and $T$, with very little discounting of repeated data and of excess capacity.

\medskip

\noindent\textbf{Two-stage fit.} One may wonder whether the one-nominal-pass law obtained above also describes training to convergence. To address this, we study how this law extends to training up to convergence, and extend our fitting procedure to a second stage, in which the decay parameters, which set the discounting of repeated data and of excess model capacity and which the nominal pass constrains only weakly, are refit as training enters the data-constrained regime, following \citet{muennighoff2025scalingdataconstrainedlanguagemodels}. Here, we take the first stage to be the fit of Eq.~\eqref{eq:first-pass-fit}, which uses about half of the checkpoints, and in the second stage we fix $E$, $A$, $\alpha$, $B$, and $\beta$ at their one-nominal-pass values and refit only $\tau_D$ and $\tau_N$ with the same objective. The principle is to constrain the scaling exponents, the loss floor, and the coefficients to their values in the nominal-pass regime, and to assess how the resulting law describes training on repeated data once $\tau_D$ and $\tau_N$ are adjusted using all checkpoints. This procedure gives $\tau_D\simeq9.43$ and $\tau_N\simeq3057$. The nominal pass, in which only the smaller datasets are repeated, constrains the discounting of repeated data weakly, so the decrease of $\tau_D$ from 31.7 to 9.43 arises primarily from the repeated passes over BVD, which enter only in the second stage. The value of $\tau_N$ remains large, and the capacity correction is negligible on the full corpus (it remains substantial on the small corpus fractions, on which the reference capacity $K$ is much smaller than the encoder size).

Table~\ref{tab:fit-comparison} compares the two-stage fit of the nominal-pass scaling law with the joint fit of the main scaling law (Section~\ref{sec:scaling}), using the root-mean-square error (RMSE) of the predicted test loss over all 356 checkpoints of the fitting runs, the MAPE on the four held-out ViT-L runs, and the leave-one-run-out MAPE, for which we refit with each run removed in turn (repeating both stages for the two-stage fit) and predict the checkpoints of the removed run. Both fits are of high quality. The two-stage fit predicts the held-out runs with a MAPE of 1.72\%, compared with 1.31\% for the joint fit, and the leave-one-run-out MAPEs are 3.09\% and 1.75\%, respectively, so that both laws predict runs not used in the fit to within about 3\%, and they differ by 0.4 percentage points on the held-out runs. The somewhat larger errors of the two-stage fit are expected, since five of its seven parameters are determined from about half of the checkpoints.  The two laws, however, make nearly the same predictions for the six encoders trained on the full corpus, to within 1.1\% at convergence, which is smaller than the error of either law in predicting runs not used in its fit. At the scales currently accessible, the uncertainty of the fits therefore does not allow us to discriminate between the two laws.

\begin{table}[h]
    \centering
    \small
    \caption{\small Comparison of the joint fit of the main scaling law (Eq.~\eqref{eq:fitted-scaling}) and the two-stage fit of the nominal-pass scaling law (Eq.~\eqref{eq:first-pass-fit}). The RMSE of the predicted test loss is computed over all 356 checkpoints of the 18 fitting runs. The held-out MAPE is computed on the four held-out ViT-L runs, averaged over all their checkpoints (``all points'') or over the four per-run MAPEs (``equal runs''). The leave-one-run-out MAPE is averaged equally over the removed runs. For the two-stage fit, the removed run is excluded from both stages.}
    \label{tab:fit-comparison}
    \setlength{\tabcolsep}{5pt}
    \renewcommand{\arraystretch}{1.15}
    \begin{tabular}{@{}lrrrr@{}}
        \toprule
        Fit
        & \shortstack{RMSE}
        & \multicolumn{2}{c}{Held-out MAPE (\%)}
        & \shortstack{Leave-one-run-out\\MAPE (\%)} \\
        \cmidrule(lr){3-4}
        & & All points & Equal runs & \\
        \midrule
        Joint fit, main scaling law               & 0.00578 & 1.315 & 1.333 & 1.75 \\
        Two-stage fit, nominal-pass scaling law   & 0.01222 & 1.720 & 1.773 & 3.09 \\
        \bottomrule
    \end{tabular}
\end{table}

\medskip

\noindent\textbf{LeVJEPA is more efficient on fresh data.} The nominal-pass scaling law differs from the main scaling law primarily in the data exponent, $\beta\simeq0.514$ compared with $\beta\simeq0.326$, whereas the model exponent is nearly unchanged, $\alpha\simeq0.251$ compared with $\alpha\simeq0.264$. This means that, for example, a tenfold increase of $D_{\rm eff}$ would reduce the data term by 69\% in the nominal-pass scaling law and by 53\% in the main scaling law. The steeper data exponent implies that on mostly fresh data the loss of LeVJEPA decreases faster with the number of clips than indicated by the main scaling law, and hence that LeVJEPA is more data efficient when fresh data are available.

\subsection{Compute-Optimal Scaling on Fresh Data}
\label{sec:fresh-data}

It is instructive to understand what the nominal-pass scaling law of LeVJEPA implies for training on fresh data. The nominal-pass first-stage fit yields the lowest MAPE on three held-out ViT-L runs, evaluated on checkpoints within one nominal pass: 0.66\%, compared with 1.37\% for the two-stage fit and 1.28\% for the main scaling law fit, suggesting that the nominal-pass fit is the most suitable to use when attempting to estimate the behavior on fresh data. Thus, we use the nominal-pass scaling law to estimate how a compute budget should be divided between model size and data when fresh data are abundant. After one nominal pass, $D_{\rm eff}=cT$ with a constant $c\simeq0.95$ that does not depend on the size of the corpus, and Eq.~\eqref{eq:effective-scaling} reduces to
\begin{equation}
    \ell(N,T) = E + AN^{-\alpha} + B\,(cT)^{-\beta},
    \qquad C=\kappa N^{q}T,
    \label{eq:fresh-law}
\end{equation}
where we have set $N_{\rm eff}=N$, since the capacity correction is negligible at the compute-optimal allocation. The limit of fully fresh data corresponds to $c=1$. Minimizing Eq.~\eqref{eq:fresh-law} over $N$ at fixed $C$ gives $\alpha AN_\star^{-\alpha}=q\beta B\,(cT_\star)^{-\beta}$ (here, the star denotes the compute-optimal values for training over one nominal pass, as distinct from $N_{\rm opt}$, $T_{\rm opt}$, and $\widehat{\ell}_{\rm opt}$ for training over multiple passes (Section~\ref{compute-optimal-allocation})), which together with the compute constraint yields (Appendix~\ref{app:compute-optimal-derivation})
\begin{equation}
\begin{gathered}
    \ell_\star-E\propto C^{-\gamma},\qquad
    N_\star\propto C^{a},\qquad
    T_\star\propto C^{b},\qquad
    T_\star\propto N_\star^{\rho},\\
    \gamma=\frac{\alpha\beta}{\alpha+q\beta},\qquad
    a=\frac{\beta}{\alpha+q\beta},\qquad
    b=\frac{\alpha}{\alpha+q\beta},\qquad
    \rho=\frac{\alpha}{\beta}.
\end{gathered}
\label{eq:fresh-exponents}
\end{equation}
The optimum in the loss therefore follows a power law in $C$, unlike on a fixed corpus, on which the compute-optimal allocation has no closed form and is characterized by its local slope (Section~\ref{compute-optimal-allocation}). The exponents do not depend on $c$ ($c$ enters only the prefactors) or on the decay parameters, and are therefore the same for the nominal-pass fit, for the two-stage fit, and for fully fresh data. We thus obtain
\begin{equation}
  {\setlength{\fboxsep}{7pt}%
   \colorbox{blue!5}{$\displaystyle
     \ell_\star-E\propto C^{-0.176},\qquad
     N_\star\propto C^{0.699},\qquad
     T_\star\propto C^{0.342},\qquad
     T_\star\propto N_\star^{0.489},$}}
  \label{eq:fresh-allocation}
\end{equation}
compared with $\ell_\star-E\propto C^{-0.151}$, $N_\star\propto C^{0.570}$, $T_\star\propto C^{0.463}$, and $T_\star\propto N_\star^{0.812}$ for the fresh-data limit of the main scaling law, taken by setting $D_{\rm eff}=T$ and $N_{\rm eff}=N$ in Eq.~\eqref{eq:fitted-scaling}, i.e., $c=1$ in Eq.~\eqref{eq:fresh-law} with the parameters of the main scaling law.

Since the model exponents of the two laws are nearly equal, the difference arises from the data exponent. With a steeper $\beta$, fewer additional clips are needed to reduce the data term, and the optimum allocates a larger share of additional compute to model size. A tenfold increase in compute corresponds to a $5.0\times$ larger encoder trained on $2.2\times$ more clips under the nominal-pass scaling law, compared with $3.7\times$ and $2.9\times$ under the main scaling law. The compute exponent increases from $\gamma\simeq0.151$ to $0.176$, i.e., a tenfold increase in compute reduces the reducible loss by 33\% instead of 29\%. On the full corpus, the compute-optimal allocation of the main scaling law has a local slope $\mathrm{d}\log T_{\rm opt}/\mathrm{d}\log N_{\rm opt}$ of 0.845 before and 0.615 after the end of the first pass over BVD (Figure~\ref{fig:compute-optimal-fixed-corpus}(c)). The nominal-pass value $\rho\simeq0.489$ lies below both, so that the sublinear growth of the compute-optimal number of clip draws with model size found in Section~\ref{compute-optimal-allocation} is more pronounced under the nominal-pass scaling law.

\section{Comparison with Other Scaling Laws: LeVJEPA Allocates More Compute to Model Size on Fresh Data}

To the best of our knowledge, this is the first scaling-law study of video JEPA models that scales the size of the encoder in pretraining.\footnote{\citet{zholus2026robojepa} fit the loss of an action-conditioned predictor (22M--8B parameters) trained on a frozen V-JEPA~2.1 encoder, so their result does not qualify as a scaling law for pretraining.} To assess the significance of our results, it is instructive to compare our LeVJEPA scaling laws with those previously reported in the literature, which inevitably differ from ours in the model architecture, the data domain, or both. We caution that such a comparison may confound several factors, not only the data type (video or language) and the model architecture, but possibly also the training protocol, among other differences. Nonetheless, we take the view that such a comparison is a useful step toward understanding the origin of neural scaling laws and how they shape optimization. In this spirit, we identify the ways in which our scaling exponents differ from prior results, and motivate future studies to compare LeVJEPA with other settings in a more controlled fashion.

We note that we are not aware of any study that fits a scaling law for video on repeated data. On the other hand, scaling laws for training on fresh data have been reported for video~\citep{pearce2025scaling,rajasegaran2025empirical,ge2026chimeradesigningchinchillascalinghybrid}, image~\citep{liang2026scaling,chickering2026abra}, and language~\citep{hoffmann2022training,beck2026xlstmscaling}. We therefore restrict the comparison to our nominal-pass scaling law, which approximates the fresh-data limit, and to results for models trained on fresh data at comparable scales, with the largest models at about $10^9$ parameters or beyond.

Most, if not all, scaling studies have focused on sequence models, primarily Transformers. In video pretraining, the Chimera video diffusion transformer~\citep{ge2026chimeradesigningchinchillascalinghybrid} obtained a compute exponent nearly equal to ours, $\gamma\simeq0.180$ compared with $0.176$, but a larger ratio of the model to the data exponent, $\rho=\alpha/\beta\simeq0.84$ compared with $0.49$.\footnote{Autoregressive video pretraining (15M--1.9B parameters)~\citep{rajasegaran2025empirical} reports only $L\propto C^{-0.038}$ without a loss floor, so a comparison with our law is not appropriate. \citet{pearce2025scaling} study causal Transformers trained by next-token prediction on tokenized gameplay video and actions, and find that the compute-optimal allocation shifts with the number of tokens per frame, which differs substantially from ours, so a direct comparison is not appropriate.} For language models, \citet{beck2026xlstmscaling} find nearly the same compute exponent of the loss for an xLSTM as for a Transformer trained under the same conditions ($0.047$ and $0.048$, fitted without a loss floor), and nearly the same compute-optimal allocation ($\rho\simeq0.76$ and $0.74$), but the xLSTM reaches a lower loss at the same compute, i.e., the change of architecture shifts the prefactor of the loss downward but does not change the exponents. It therefore suffices for our purposes to take the Chinchilla scaling~\citep{hoffmann2022training} as representative of sequence models on language data, and compare our exponents with its exponents. Chinchilla (70M--16B parameters) obtains a compute exponent close to ours, $\gamma\simeq0.155$, but $\alpha\simeq0.339$ exceeds $\beta\simeq0.285$, the reverse of LeVJEPA, giving $a\simeq0.457$ and $\rho\simeq1.19$.

\begin{table}[b]
    \centering
    \small
    \caption{\small Scaling exponents on fresh data (Eq.~\eqref{eq:fresh-exponents}). The LeVJEPA row uses the nominal-pass law in the form of Eq.~\eqref{eq:fresh-law}. Training data are counted in clips for LeVJEPA, visual tokens for the Chimera video diffusion transformer, and text tokens for Chinchilla, so this comparison concerns the functional forms of the laws, not their absolute values. For Chimera, $N$ counts activated parameters.}
    \label{tab:fresh-exponents}
    \setlength{\tabcolsep}{4pt}
    \renewcommand{\arraystretch}{1.15}
    \begin{tabular}{lrrrrrr}
        \toprule
        Scaling law & $\alpha$ & $\beta$ & $a$ & $b$ & $\gamma$ & $\rho$ \\
        \midrule
        \rowcolor{blue!5}
        \textbf{LeVJEPA fresh-data law}
            & 0.251 & 0.514 & 0.699 & 0.342 & 0.176 & 0.489 \\
        Chimera~\citep{ge2026chimeradesigningchinchillascalinghybrid}
            & 0.330 & 0.394 & 0.544 & 0.456 & 0.180 & 0.838 \\
        Chinchilla~\citep{hoffmann2022training}
            & 0.339 & 0.285 & 0.457 & 0.543 & 0.155 & 1.190 \\
        \bottomrule
    \end{tabular}
\end{table}

\begin{figure}[t]
    \centering
    \includegraphics[width=\linewidth]{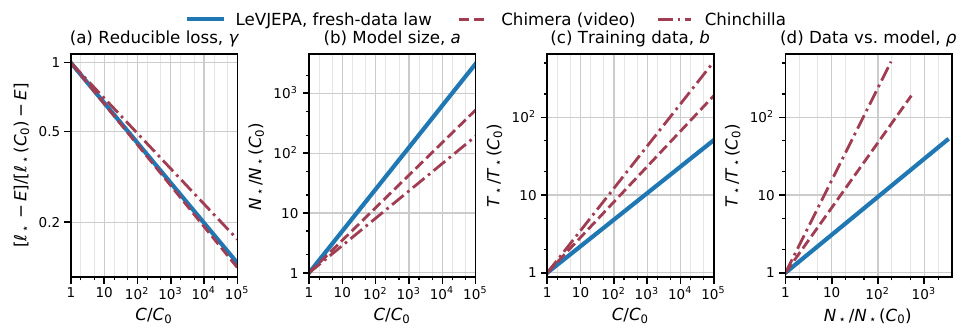}
    \caption{\small\textbf{Compute-optimal allocation on fresh data.} Compute-optimal (a) reducible loss, (b) model size, and (c) training data against compute, and (d) training data against model size, for the LeVJEPA fresh-data law, Chimera~\citep{ge2026chimeradesigningchinchillascalinghybrid}, and Chinchilla~\citep{hoffmann2022training} (Table~\ref{tab:fresh-exponents}). Each quantity is normalized to its value at a reference compute $C_0$, so that each curve is a power law set by a single exponent, $\gamma$, $a$, $b$, or $\rho$.}
    \label{fig:fresh-compute-comparison}
\end{figure}

Table~\ref{tab:fresh-exponents} lists the scaling exponents of the LeVJEPA fresh-data law and contrasts them with those of Chimera and Chinchilla. This comparison is further illustrated in Figure~\ref{fig:fresh-compute-comparison}, which compares their functional forms by normalizing each quantity to its value at a reference compute $C_0$, thereby removing the prefactor, e.g., $(\ell_\star(C)-E)/(\ell_\star(C_0)-E)=(C/C_0)^{-\gamma}$, so that each curve depends only on its exponent, $a$, $b$, $\gamma$, or $\rho$. A few observations stand out. First, the LeVJEPA fresh-data law not only shows that LeVJEPA is data efficient ($\beta>\alpha$), as noted in Section~\ref{sec:one-pass-fits}, but also has a larger compute exponent than Chinchilla, $\gamma\simeq0.176\pm0.011$ compared with $0.155$ (the uncertainty is obtained by translating the out-of-sample error of 1.7\% into an uncertainty on the exponent over our range of compute, assuming a fixed $E$). Second, though Chimera has nearly the same compute exponent as LeVJEPA, $\gamma\simeq0.180$, LeVJEPA is more data efficient, with $\rho=\alpha/\beta\simeq0.49$ compared with $0.84$. Third, as compute is scaled, the compute-optimal allocation of LeVJEPA shifts toward model size, $N_\star\propto C^{0.70}$, faster than for Chimera ($C^{0.54}$) and for Chinchilla ($C^{0.46}$), and the amount of data grows with model size as $T_\star\propto N_\star^{0.49}$, close to a square root, rather than nearly linearly as for Chimera ($N_\star^{0.84}$) and Chinchilla ($N_\star^{1.19}$). If this behavior holds at larger scales (our largest encoder is close in size to the video JEPA encoders trained in industry), compute-optimal training of LeVJEPA on fresh data would favor aggressive scaling of the model size with comparatively little additional data.

\section{Related Work}
\label{sec:related-work}

\noindent\textbf{Joint-embedding predictive architectures.} JEPA was proposed as an architecture that learns by predicting in a learned representation space instead of the input space~\citep{lecun2022path}, and was first realized for images in I-JEPA~\citep{assran2023self}. V-JEPA, V-JEPA~2, and V-JEPA~2.1 extended this approach to video~\citep{bardes2024revisiting,assran2025vjepa2,murlabadia2026vjepa21}. LeJEPA introduced SIGReg, a regularizer that prevents representation collapse without the heuristics used in earlier JEPA models~\citep{balestriero2025lejepa}, and LeVJEPA adapted it to efficient video pretraining~\citep{kuhn2026levjepa}, the recipe we adopt here. More recently, RoboJEPA~\citep{zholus2026robojepa} fitted the loss of an action-conditioned predictor trained on a frozen visual encoder as the predictor is scaled, whereas we scale the visual encoder itself in pretraining.

\medskip

\noindent\textbf{Scaling laws.} Empirical scaling laws relate the test error of neural networks to model size, data size, and compute~\citep{hestness2017deep,rosenfeld2020constructive}. For Transformer language models, \citet{kaplan2020scaling} established power laws in model size and data size, and \citet{hoffmann2022training} determined the compute-optimal allocation between the two. The two studies arrived at different allocations, a discrepancy that was later attributed to FLOP accounting, optimization procedures, and fitting choices~\citep{porian2024resolving,li2025misfitting}. Compute-optimal allocations have also been determined for text encoders~\citep{dervishi2025training}. The Chinchilla law~\citep{hoffmann2022training} describes training on fresh data. For training on repeated data, \citet{muennighoff2025scalingdataconstrainedlanguagemodels} introduced an effective data size and an effective model size, which account for the diminishing returns of repeated passes over the data and of excess model capacity when data are limited. Data-constrained training has since been studied further~\citep{kim2025pretraining,lovelace2026prescriptive,xu2026dataconstrained,bryant2026practical,baron2026improving}, and scaling laws have been formulated for mixtures of data sources~\citep{shukor2025scaling,sedova2026scaling}. We adopt the parametrization of \citet{muennighoff2025scalingdataconstrainedlanguagemodels} and extend it to a mixture of datasets sampled with fixed weights, in which each dataset is repeated at a different rate. \citet{hagele2024scaling} showed that training at a constant learning rate allows the checkpoints of one run to serve several compute budgets, so that scaling laws can be fitted from fewer runs. Similar to \citet{kaplan2020scaling} and \citet{hagele2024scaling}, we fit our scaling laws to multiple checkpoints per run, all taken in the constant-learning-rate phase.
\medskip

\noindent\textbf{Scaling in vision and video.} In vision, \citet{zhai2022scaling} characterized how the downstream performance of Vision Transformers scales with model size, data size, and compute, and \citet{alabdulmohsin2023getting} determined the compute-optimal shape of the architecture. Scaling laws have been fitted for autoregressive generative models of images and video~\citep{henighan2020scaling}, contrastive language--image pretraining~\citep{cherti2023reproducible}, image diffusion transformers~\citep{liang2026scaling,chickering2026abra}, video diffusion transformers~\citep{yin2025precise,ge2026chimeradesigningchinchillascalinghybrid}, autoregressive video pretraining~\citep{rajasegaran2025empirical}, and world models trained on tokenized video and actions~\citep{pearce2025scaling}. Self-supervised representation learning on images~\citep{goyal2019scaling,fan2025scaling} and masked video modeling~\citep{wang2023videomae} have also been shown to improve with scale. In contrast to these works, we establish a predictive scaling law for the pretraining test loss of a self-supervised latent-prediction model, LeVJEPA, in encoder size, corpus size, and number of clip draws, while explicitly accounting for repeated data.

\medskip

\noindent\textbf{Pretraining loss and downstream performance.} The relationship between the pretraining loss and downstream performance has been examined for autoregressive image models~\citep{elnouby2024scalable}, LeJEPA~\citep{balestriero2025lejepa}, and language models, for which the loss predicts the error averaged over a suite of downstream tasks~\citep{gadre2024language}, while the performance on individual tasks is hard to predict~\citep{lourie2025scaling} and can degrade with scale for text encoders~\citep{dervishi2026separating}. We find that the LeVJEPA test loss correlates strongly with the performance on individual tasks in image recognition, video understanding, and robotic manipulation, across encoder sizes and training checkpoints.

\section{Conclusion}
\label{sec:discussion}

Scaling laws provide a quantitative basis for the optimal allocation of compute between model size and training data. In this work, we extend this perspective to JEPA models and empirically determine their scaling laws. A key complication is that video data are much more expensive to obtain and store than text, so that, under limited resources, it is typical to train for multiple passes over each dataset. Explicitly modeling this effect by accounting for the effective data size and the effective model size, we derive a scaling law useful for practitioners under the current paradigm of training to convergence, which we refer to as the main LeVJEPA scaling law.

A scaling law that predicts a reduction of the test loss with increased compute, while useful, is not sufficient on its own to imply improved learned representations. Unlike next-token prediction in token space, the JEPA objective, defined in a learned latent space, makes its relationship to downstream capabilities less clear. However, we find a strong correlation between the LeVJEPA test loss and the performance on individual downstream tasks across image recognition, video understanding, and robotic manipulation, a behavior that deviates from that of language models, for which the performance on individual tasks is hard to predict from the pretraining loss. Importantly, this downstream performance generally improves with increasing encoder size. This connection makes our main scaling law directly useful for estimating compute needs in practice, without the need to correlate the pretraining test loss with mid- and post-training test losses, as may be needed in other domains.

We have also fitted a scaling law over one nominal pass, composed mostly of fresh data (73\% of the clip draws), and found a scaling law, dubbed the LeVJEPA nominal-pass scaling law, whose data exponent is notably larger than that of our main scaling law, highlighting that on fresh data LeVJEPA is more data efficient. A comparison of the fresh-data limit of this law (Eq.~\eqref{eq:fresh-law}) with the functional forms of other scaling laws in the literature suggests that the fresh-data scaling of LeVJEPA favors allocating compute to model size. This finding motivates further investment in the curation of high-quality fresh video data for one-pass training at scale, with the expectation that, even if data remain limited, LeVJEPA is capable of performing optimally by aggressive scaling of the model size. Furthermore, our findings highlight the need for better data pipelines to train on terabytes and petabytes of data at scale without being bottlenecked by storage and data transfer, as well as for further optimization of LeVJEPA to enhance its efficiency, for example, by exploring the use of looped Transformers~\citep{ekbote2026loop,chen2026model} or state-space models~\citep{gu2024mamba}, which can be more compute efficient, to improve performance in production. Future work will address these questions.

\medskip

\noindent\textbf{Limitations.} Our results are based on a training recipe for a mixture of datasets sampled with fixed weights (Table~\ref{tab:data-mixtures}), in which each dataset is repeated at a different rate from the others. Using this training recipe, we derived our main scaling law (Eq.~\eqref{eq:fitted-scaling}), which directly serves practitioners under the currently widely deployed practice of training to convergence. We used the same data mixture to derive the nominal-pass scaling law (Eq.~\eqref{eq:first-pass-fit}), but even over one nominal pass, in which about 73\% of the clip draws still visit fresh segments, this law is not truly a scaling law on fresh data, and thus future work should address this limitation.  Furthermore, the out-of-sample error of our scaling laws of about 2\% corresponds to an uncertainty of about 6\% in the compute exponent (e.g., $\gamma\simeq0.176\pm0.011$ for the nominal-pass scaling law), and thus, because compute scales as $C\propto(\ell-E)^{-1/\gamma}$, translates, for example, into an uncertainty of about 30\% in the compute predicted when extrapolating over two orders of magnitude. A more precise scaling law would therefore require experiments at much larger scales, perhaps about 100 times our compute, an endeavor that may become relevant if video pretraining scales to this regime in the future. Finally, the comparison with the scaling laws of Transformer-based sequence models (Table~\ref{tab:fresh-exponents}), while instructive as a mathematical exercise, does not imply that LeVJEPA will outperform these models, or more broadly that latent-space models will outperform autoregressive token-space models, on the same task. Future work should investigate the performance of LeJEPA compared with token-space models on both text and video under controlled conditions.

\medskip

Looking ahead, we hope that our results stimulate more investment in scaling video pretraining and robotics training using refined JEPA models, taking advantage of their ability to effectively learn representations from limited amounts of data. Ultimately, we hope that this work contributes to a broader search for learning paradigms that not only scale predictably, but also fundamentally change the intelligent capabilities that can be learned with additional compute and data.

\section*{Acknowledgments}
This work was supported in part by a gift from Jump Trading (A.~Z.~L., H.~S., Y.~D., M.~L., and J.~S.), co-funded by the European Union (ERC, TAIPO, 101088594, to Florian Buettner in support of L.~K.), and supported by resources provided by Advanced Micro Devices, Inc.\ (AMD) (A.~Z.~L., H.~S., Y.~D., M.~L., and J.~S.). Views and opinions expressed are those of the authors only and do not necessarily reflect those of the European Union or the European Research Council. Neither the European Union nor the granting authority can be held responsible for them.

\bibliographystyle{plainnat}
{\small
    \bibliography{references}
}

\appendix
\startcontents[appendix]

\clearpage

\section*{Appendix Contents}
\printcontents[appendix]{}{1}[2]{}

\section{Data Preparation}
\label{app:data-processing}

In this appendix, we provide details of the data preparation, including the preprocessing, data format, and storage requirements. We resample all videos to 8 fps and resize each frame proportionally so that the shorter side is 384 pixels (landscape $1920\times 1080\rightarrow 682\times 384$ and portrait $1080\times 1920\rightarrow 384\times 682$). Videos with fewer than 16 frames (2~s) after resampling are discarded since they cannot provide a single clip. Each video is divided into 64-frame (8~s) segments and we retain the shorter final segment (Figure~\ref{fig:data-sampling}). 

We use the Lance dataset format to enable efficient random clip access without loading complete videos. Blob v2 columns, supported by data storage version 2.2, store the compressed data separately from the metadata~\citep{lanceBlobAPI}. Together with our per-frame byte index, this allows the data loader to fetch only the parts needed in each batch. More specifically, the original LeVJEPA uses frame-Lance, whereas we use H.264-compressed video-Lance as a compromise between storage and throughput. This is then efficiently decoded on AMD GPUs with rocDecode during data loading. In Table~\ref{tab:lance} we show profiling results with different Lance formats.

\begin{table}[htb]
    \centering
    \small
    \caption{\small Storage and training-throughput comparison based on a K710 dataset profiling run across 8 MI355X GPUs.}
    \label{tab:lance}
    \setlength{\tabcolsep}{5pt}
    \renewcommand{\arraystretch}{1.3}
    \begin{tabular}{@{}lrr@{}}
        \toprule
        Lance format & Storage (TiB) & Clips/s \\
        \midrule
        JPEG frame-Lance
            & 1.57 & \textbf{5197} \\
        Original MP4 video-Lance
            & 1.36 & 3373 \\
        Indexed H.264 video-Lance
            & \textbf{0.295} & 4061 \\
        \bottomrule
    \end{tabular}
\end{table}
From the table, the indexed H.264 video-Lance uses 20\% of storage but maintains decent throughput. After preprocessing, the four pretraining datasets totaling 170,017 video hours occupy 33.7 TiB. The egocentric and robotic fine-tuning data occupy 5.65 TiB of storage.

\section{Hyperparameter Selection}
\label{app:hyperparameters}

In this appendix, we explain how we select the optimizer, number of input frames, SIGReg weight, and batch size used in the formal scaling experiments. These comparison sweeps use PE Video, K710, and SSv2 to reduce hyperparameter sweep cost. To reflect the proportion of each dataset in the total, these sweeps draw 4 clips per PE Video, 2 per K710, and 1 per SSv2 per epoch, giving approximate clip proportions of 73\%, 24\%, and 3\%. 

For the context-length, SIGReg-weight, and batch-size sweeps, we freeze the final EMA encoder and train single-block attentive probes on ImageNet-1K and SSv2 validation sets for 20 epochs. Each probe uses one learned query and a cross-attention block with 12 heads and an MLP, followed by a linear classifier. We report the top-1 validation accuracy. The optimizer comparison is assessed with pretraining loss. 

\subsection{AdamW and the Hybrid Optimizer}
\label{app:optimizer-selection}

We compare training runs with AdamW applied to all parameters with a hybrid that uses Muon for two-dimensional parameter tensors and AdamW for the remaining parameters. Both runs train ViT-B for 50 epochs, using a batch size of 3,072 and a peak learning rate of $4\times 10^{-4}$. Each clip contains 16 frames and supplies one global and ten local views. We use a SIGReg weight of 0.02, following the original convention in LeVJEPA~\citep{kuhn2026levjepa}. 

\begin{figure}[h]
    \centering
    \includegraphics[width=\linewidth]{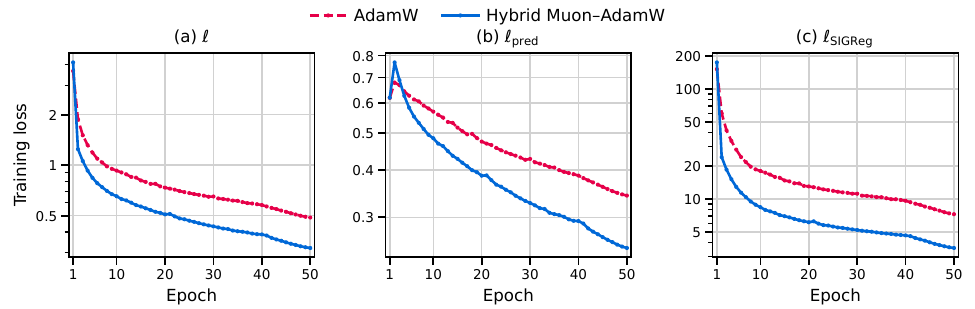}
    \caption{\small\textbf{ViT-B pretraining loss with AdamW and with the Muon--AdamW hybrid.} (a) Total loss $\ell$, (b) prediction loss $\ell_{\rm pred}$, and (c) unweighted SIGReg loss $\ell_{\rm SIGReg}$ against the training epoch (pass). Both runs use the same warmup-stable-decay (WSD) schedule. }
    \label{fig:optimizer-selection}
\end{figure}

Figure~\ref{fig:optimizer-selection} shows the training loss comparison. After 50 epochs, the hybrid optimizer reaches a total training loss of $0.321$, compared with $0.488$ for AdamW, with both lower prediction and SIGReg losses. We therefore use the hybrid in subsequent and formal scaling experiments. 

\subsection{Context Length}
\label{app:context-length}

We run an ablation to test how context length and temporal coverage affect model performance. At a fixed context length (number of frames), increasing the stride (e.g., stride$=2$ means we take every other frame) covers a longer temporal interval but samples motion more sparsely. Using more frames, however, comes at the cost of processing more tokens and slowing training. All runs train ViT-B for 10 epochs, batch size 1,024, SIGReg weight 0.02. Each run uses four AMD Instinct MI355X GPUs. Table~\ref{tab:context-length} shows the downstream performance and GPU-hours comparison.

\begin{table}[h]
    \centering
    \small
    \caption{\small
        Top-1 validation accuracy (\%) and pretraining cost
        after 10 epochs.
    }
    \setlength{\tabcolsep}{5pt}
    \renewcommand{\arraystretch}{1.3}
    \label{tab:context-length}
    \begin{tabular}{@{}rrrrrr@{}}
        \toprule
        Frames & Stride & GPU-hours & ImageNet-1K & SSv2 \\
        \midrule
        8  & 1 &  10.06 & 45.2 & 12.7 \\
        8  & 2 &  10.21 & 45.3 & 13.9 \\
        16 & 1 &  18.42 & \textbf{46.5} & \textbf{17.6} \\
        \bottomrule
    \end{tabular}
\end{table}

As the table shows, extending coverage (stride $1\rightarrow 2$) with 8 frames gives little improvement on ImageNet-1K but noticeable improvement on SSv2. With the same temporal coverage, increasing frames to 16 improves performance on both significantly despite the training cost tradeoff, especially SSv2 where more frames and coverage help with action recognition. Therefore, we use 16-frame clips in our production runs for their higher accuracy.

\subsection{SIGReg Weight}
\label{app:sigreg-weight}

The SIGReg weight controls the strength of distributional regularization relative to the prediction loss between global and local views. LeVJEPA uses a fixed weight of 0.02 without tuning. To assess whether this choice transfers to our training setup, we compare weights in $\{0.01, 0.02, 0.06, 0.10\}$. We pretrain each model for 10 epochs using 16-frame clips at stride 1 and batch size 1,024. Table~\ref{tab:sigreg-weight} shows the results. Among the tested SIGReg weights, 0.06 gives the highest top-1 accuracy on both ImageNet-1K and SSv2. We therefore select $\lambda=0.06$ for our production runs. 

\begin{table}[h]
    \centering
    \small
    \caption{\small Downstream evaluation results for different SIGReg weights.}
    \setlength{\tabcolsep}{5pt}
    \renewcommand{\arraystretch}{1.3}
    \label{tab:sigreg-weight}
    \begin{tabular}{@{}ccc@{}}
        \toprule
        $\lambda$ & ImageNet-1K & SSv2 \\
        \midrule
        0.01 & 52.012 & 30.464 \\
        0.02 & 52.230 & 30.214 \\
        0.06 & \textbf{59.310} & \textbf{36.901} \\
        0.10 & 58.840 & 36.086 \\
        \bottomrule
    \end{tabular}
\end{table}

\subsection{Batch Size}
\label{app:batch-size}

The batch size determines how many clips contribute to each optimizer update. We compare batch sizes of 1,024, 2,048, 3,072, and 4,096. Each run uses 16-frame clips at stride 1, a SIGReg weight of 0.02, and 10 pretraining epochs (passes). As in the definition of SIGReg in Eq.~\eqref{eq:sigreg-loss}, the SIGReg regularizer scales with the batch size we use. Table~\ref{tab:batch-size} gives the results. Under this comparison, a batch size of 1,024 gives the highest top-1 accuracy on both ImageNet-1K and SSv2. Therefore, we use batch size 1,024 consistently in production. 

\begin{table}[h]
    \centering
    \small
    \caption{\small Top-1 accuracy (\%) across batch sizes.}
    \setlength{\tabcolsep}{5pt}
    \renewcommand{\arraystretch}{1.3}
    \label{tab:batch-size}
    \begin{tabular}{@{}rrrr@{}}
        \toprule
        Global batch & Updates & ImageNet-1K & SSv2 \\
        \midrule
        1,024 & 10,500 & \textbf{46.4} & \textbf{17.4} \\
        2,048 & 5,250 & 34.100 & 6.97 \\
        3,072 & 3,500 & 27.8 & 5.11 \\
        4,096 & 2,620 & 24.1 & 4.72 \\
        \bottomrule
    \end{tabular}
\end{table}

\section{Training Protocol}
\label{app:production-training}

In Section~\ref{sec:protocol} we give an overview of the empirical protocol used in our training. Here we provide the full details. Based on the parameters selected from the hyperparameter sweeps in Appendix~\ref{app:hyperparameters}, we keep them fixed across encoder sizes and data fractions. 

\medskip

\noindent\textbf{Clip sampling.} Each optimizer update uses a batch size of 1,024 clips, distributed across eight GPUs. We sample the clips in proportion to the weights in Table~\ref{tab:data-mixtures}. As described in Section~\ref{sec:data}, each video is divided into 8~s segments, with the final part retained as a separate segment if it is shorter than 8~s. Within each data source, we visit the video segments in shuffled order, sampling one 16-frame (2~s) clip on each visit. Visiting every segment once completes one pass through that source; we then reshuffle the segments and begin another pass. On each visit, we resample the start of a 16-frame clip. Clips may cross segment boundaries but stay within their source video. Each visit randomly draws a starting frame, so revisiting a segment can produce a different clip. If the starting frame lies in the last 16 frames of the segment, it extends beyond to the next segment but must remain within the same video. We impose an explicit cap such that if the final segment contains fewer than 16 frames, we use the video's last 16 frames as a clip. 

\medskip

\noindent\textbf{Views and augmentations.} The prediction objective compares embeddings of different spatial views of the same clip. We construct one global view, covering most of the frame, and six local views, covering smaller regions. This follows the multi-crop strategy of~\citet{caron2020unsupervised} and DINO, adapted to video in LeVJEPA. All seven views contain the same 16 frames. The global crop covers 80--100\% of the frame area and is resized to $224\times224$ pixels. Each local crop covers 2--40\% and is resized to $96\times96$ pixels. Crop aspect ratios are between $3/4$ and $4/3$, and each view is independently flipped horizontally with probability 0.5. The global view receives no photometric augmentation. For each local view, we apply color jitter with probability 0.8, using brightness, contrast, and saturation settings of 0.4, 0.4, and 0.2, respectively. We also apply grayscale conversion with probability 0.2. These settings follow DINO, with hue jitter omitted. We sample the crop and augmentation parameters once per view and apply them identically to all 16 frames.  

\medskip

\noindent\textbf{Optimizer and EMA.}
We use the hybrid Muon--AdamW optimizer described in
Section~\ref{sec:protocol}. Muon uses five Newton--Schulz iterations
and $\epsilon=10^{-7}$, and AdamW uses $\epsilon=10^{-8}$. We apply
weight decay $0.04$ to parameter tensors with two or more dimensions
and none to the rest, and clip the gradient norm at 1.0. We store the
EMA encoder weights in FP32 and use them only for evaluation. The
production EMA follows Section~\ref{sec:protocol}. For the pretraining
schedule in Section~\ref{sec:protocol}, the learning rate starts at
$10^{-4}$. In the full-corpus runs, warmup lasts 9,330 updates and
cooldown begins at update 272,147, after two passes over BVD. The
learning rate then decays linearly to zero over another 27,215
updates, for 299,362 updates in total.

\medskip

\noindent\textbf{Distributed SIGReg implementation.} Our production runs use a different SIGReg implementation from the original LeJEPA~\citep{balestriero2025lejepa}, when trained on distributed systems. We compare the two methods and justify our choice here. Following the Epps--Pulley test, the original implementation samples the same projection directions across GPUs every step, by using the same random seed. Both resample directions at every update and average the local empirical characteristic functions before evaluating the squared discrepancy in Eq.~\eqref{eq:sigreg-loss}. Our approach preserves the isotropic Gaussian population target while weakening regularization on individual directions. To see this, fix a view and frequency $\omega$, and define
\begin{equation}
    \delta_\omega(a)=\psi_a(\omega)-e^{-\omega^2/2},
    \qquad
    \mu_\omega=\mathbb{E}_a[\delta_\omega(a)],
    \qquad
    \sigma_\omega^2=
    \mathbb{E}_a|\delta_\omega(a)-\mu_\omega|^2,
\end{equation}
where $\psi_a$ is the population characteristic function along direction $a$. Assuming the same embedding population on every GPU, independent uniform direction draws, and ignoring minibatch estimation noise, we obtain 
\begin{align}
    J_{\mathrm{ind}}(\omega)
    &=
    \mathbb{E}_{a_1,\ldots,a_R}
    \left|\frac{1}{R}\sum_{r=1}^{R}\delta_\omega(a_r)\right|^2
    =|\mu_\omega|^2+\frac{\sigma_\omega^2}{R},\\
    J_{\mathrm{shared}}(\omega)
    &=
    \mathbb{E}_a|\delta_\omega(a)|^2
    =|\mu_\omega|^2+\sigma_\omega^2.
\end{align}
This justifies our intuition. In the following, we compare pretraining with these two regularizers. We pretrain ViT-B following the same recipe in Appendix~\ref{app:production-training}. Figure~\ref{fig:sigreg-directions-loss} shows the training and test loss results. As we can see, our SIGReg implementation gives much smoother loss curves, and this enables us to have clean scaling laws. 
\begin{figure}[h]
    \centering
    \includegraphics[width=\linewidth]
    {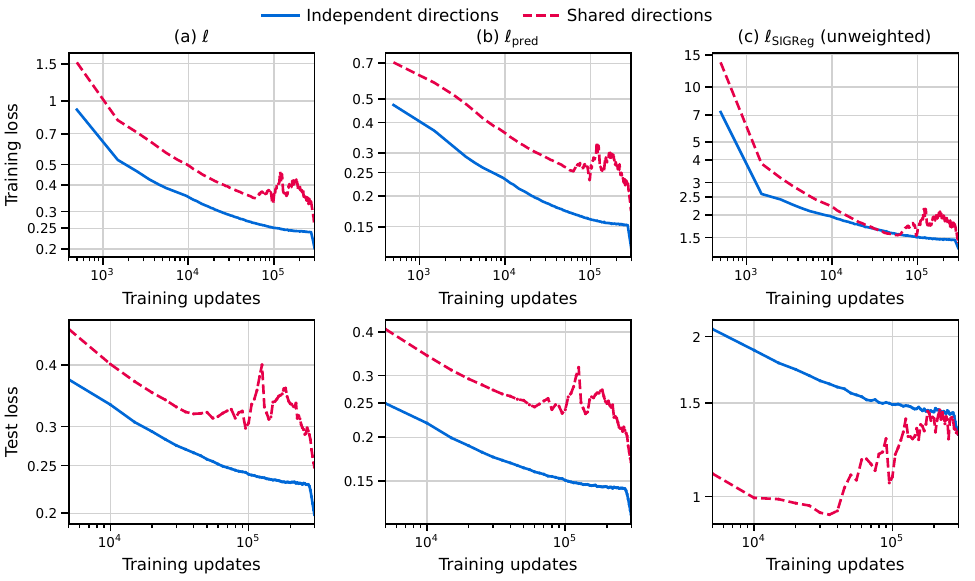}
    \caption{\small\textbf{Distributed SIGReg direction sampling.}
    ViT-B total, prediction, and SIGReg losses with independent
    directions on each GPU (blue, solid) or shared directions across GPUs
    (red, dashed).}
    \label{fig:sigreg-directions-loss}
\end{figure}

We further evaluated the end checkpoints with the four-block attentive probes on ImageNet-1K and SSv2. The results are shown in Table~\ref{tab:sigreg-directions-probes}. Thus, our method achieves better downstream performance by a large margin than the original SIGReg.

\medskip

\noindent\textbf{Robotics fine-tuning.}
We initialize from the final checkpoint after the cooldown, taking the EMA weights for the encoder and the online weights for the projector. The new EMA is initialized from the same encoder weights. We then reset the optimizer state and train for 100,000 updates on the robotics mixture of Table~\ref{tab:data-mixtures}, in which the DROID share is split equally among its two exterior cameras and its wrist camera. Unless stated otherwise, we use the same training configuration as in pretraining. The learning rate rises linearly from zero to $5\times10^{-5}$ over 3,000 updates and then follows a cosine decay~\citep{loshchilov2017sgdr} to zero at update 100,000.

\begin{table}[h]
    \centering
    \small
    \caption{\small Accuracy (\%) of four-block attentive probes
    on frozen ViT-B encoders.}
    \setlength{\tabcolsep}{5pt}
    \renewcommand{\arraystretch}{1.3}
    \label{tab:sigreg-directions-probes}
    \begin{tabular}{@{}lrrrr@{}}
        \toprule
        & \multicolumn{2}{c}{ImageNet-1K}
        & \multicolumn{2}{c}{SSv2} \\
        \cmidrule(lr){2-3}\cmidrule(l){4-5}
        Direction sampling & Top-1 & Top-5 & Top-1 & Top-5 \\
        \midrule
        Independent & \textbf{74.41 }& \textbf{93.73} & \textbf{58.78} & \textbf{85.95} \\
        Shared                       & 71.92 & 90.44 & 52.44 & 80.95 \\
        \bottomrule
    \end{tabular}
\end{table}

\section{Computing Resources}
\label{app:computing-resources}

We report allocated GPU-hours from cluster records. Each of the six full-corpus pretraining runs used one node with eight AMD Instinct MI355X GPUs and we present the GPU-hours at the same number of updates as a fair comparison. The runs complete two BVD passes (with data mixture) in 272,147 updates, followed by a 27,215-update learning-rate cooldown. We also measure the 100,000-update self-supervised robotics fine-tuning. Table~\ref{tab:computing-resources} provides a detailed GPU-hours breakdown of the pretraining and fine-tuning procedure.

Including other stages of our experiments, we estimate that the study used approximately 30,500 allocated GPU-hours of MI355X in total. We estimate 5,000 GPU-hours for exploratory runs, 8,000 for hyperparameter and recipe selection, 400 for GPU-based data pipeline experiments, 9,500 for production training, and 7,600 for downstream evaluation.

\section{Scaling Analysis}
\label{app:scaling-analysis}

In this appendix, we provide details for the scaling analyses in Sections~\ref{sec:scaling} and~\ref{sec:one-pass}. We first describe how we count training FLOPs and show why SIGReg contributes to the loss even when the embeddings follow the target Gaussian. We then derive the effective data and model capacity used in the scaling law, describe how we fit and validate the law, and compare fits with and without these corrections. Finally, we analyze how the compute-optimal allocation and loss change with the compute budget on a fixed corpus and derive the corresponding power laws for training on fresh data.

\begin{table}[!ht]
    \centering
    \small
    \caption{\small Allocated GPU-hours by encoder and training stage.
    The pretraining column reports the six-model full-data campaign.}
    \setlength{\tabcolsep}{5pt}
    \renewcommand{\arraystretch}{1.3}
    \label{tab:computing-resources}
    \begin{tabular}{@{}lrr@{}}
        \toprule
        Encoder & Full-data pretraining & Robotics encoder fine-tuning \\
        \midrule
        ViT-T & 167.8 & \textemdash \\
        ViT-S & 168.5 & 59.3 \\
        ViT-B & 175.6 & 75.5 \\
        ViT-L & 253.1 & 89.5 \\
        ViT-H & 392.3 & 131.8 \\
        ViT-G & 516.3 & 176.3 \\
        \midrule
        Total & 1,673.6 & 532.4 \\
        \bottomrule
    \end{tabular}
\end{table}

\subsection{FLOP Counts}
\label{app:flop_count}
In this section, we describe our FLOP counting procedure. We analytically count the forward and backward matrix operations in the encoder, projector, and SIGReg, taking one multiply-add as two FLOPs. We also include a small term for SIGReg. The count excludes other operations such as video decoding and communication. 

\medskip

\noindent\textbf{Patch and token counts.} As described in the main text, for each video clip we take one global view and six local views. The global view contains $16\times 14^2=3136$ patches and each local view contains $16\times 6^2=576$ patches. The patch projection therefore processes $P=6592$ patches per clip. Token dropping (95\%) retains 157 patches in the global view and 29 in each local view. Adding one \texttt{[CLS]} token per view gives sequence lengths $n_g=158$ and $n_l=30$. The linear layers in the transformer blocks scale with the sequence length, while the attention products scale with its square. Thus, the linear-layer cost depends on the total
sequence length $s_1$, and the attention-product cost depends on
the sum of squared sequence lengths $s_2$:
\begin{equation}
    s_1=n_g+6n_l=338,\qquad
    s_2=n_g^2+6n_l^2=30364.
\end{equation}

\medskip

\noindent\textbf{Per-clip cost.}
A linear layer costs six FLOPs per weight per token: two for the forward pass, two for the weight gradient, and two for the input gradient. Each of the $P$ input patches contains $3\cdot16^2=768$ pixel values. Since these values are fixed, patch projection requires only the forward pass and weight gradient, for four FLOPs per weight per patch. In each transformer block, we count both $QK^\top$ and the multiplication of the attention weights by $V$ using each view's full retained sequence length. The projector processes one \texttt{[CLS]} output per view. For SIGReg, we count the forward and backward costs of the $M=1024$ projections. We then divide the cost of SIGReg quadrature with $K=17$ nodes by the local batch size of $b=128$ clips.

Table~\ref{tab:flop-breakdown} gives the resulting counts. We use the encoder width $d$ and depth $\ell$ from Table~\ref{tab:model-family}. The MLP hidden width is $h=4d$ for ViT-T through ViT-H and $h=6144$ for ViT-G. The projector has hidden width $h_p=2048$ and output width $d_z=256$. For example, substituting $d=192$, $\ell=12$, and $h=768$ and summing the FLOP column gives $15.54$ GFLOPs per clip for ViT-T.

\begin{table}[htb]
    \centering
    \small
    \caption{\small Parameter counts and matrix training FLOPs per clip. FLOPs include forward and backward computation across all seven views. Parameters are shared across views, and $N$ counts only the encoder.}
    \setlength{\tabcolsep}{5pt}
    \renewcommand{\arraystretch}{1.3}
    \label{tab:flop-breakdown}
    \begin{tabular}{@{}lcc@{}}
        \toprule
        Operation & Parameters & Training FLOPs/clip \\
        \midrule
        Patch projection
            & $768d$ & $3072dP$ \\
        Attention QKV
            & $3\ell d^2$ & $18\ell d^2s_1$ \\
        Attention products
            & $0$ & $12\ell ds_2$ \\
        Attention output
            & $\ell d^2$ & $6\ell d^2s_1$ \\
        MLP
            & $2\ell dh$ & $12\ell dhs_1$ \\
        Projector
            & $h_p(d+d_z)$ & $42h_p(d+d_z)$ \\
        Biases, norms, and CLS
            & $\ell(9d+h)+4d+3h_p+d_z$ & $0$ \\
        SIGReg
            & $0$ & $28M(d_z+K/b)$ \\
        \midrule
        Total
            & $N+h_p(d+d_z)+3h_p+d_z$ & $F(N)$ \\
        \bottomrule
    \end{tabular}
\end{table}

\medskip

\noindent\textbf{Compute cost approximation.}
For each checkpoint, we multiply the counted per-clip cost by the number of clip draws up to that checkpoint. We fit the power law $F(N)\simeq\kappa N^q$ to the six pairs $(N_i,F_i)$ in
Table~\ref{tab:model-family}. Writing $x_i=\log(N_i/10^8)$ and
$y_i=\log(F_i/10^{10})$, we give each encoder equal weight and solve
\begin{equation}
    (\hat a,\hat q)
    =\operatorname*{arg\,min}_{a,q}
      \sum_{i=1}^{6}(y_i-a-qx_i)^2.
\end{equation}
The fit gives $\hat q\simeq0.942$ and $e^{\hat a}\simeq23.0$,
corresponding to $2.30\times10^{11}$ FLOPs per clip at $N=10^8$
encoder parameters. For $T$ clip draws, the corresponding training
compute in EFLOPs is
\begin{equation}
    \frac{C}{10^{18}}
    \simeq 23.0
    \left(\frac{N}{10^8}\right)^{0.942}
    \left(\frac{T}{10^8}\right).
    \label{eq:continuous-cost}
\end{equation}
The largest absolute relative error across the six encoders is $4.15\%$.

\subsection{Loss Floor for LeVJEPA}
\label{app:loss-floor}
Similar to \citet{hoffmann2022training} and \citet{muennighoff2025scalingdataconstrainedlanguagemodels}, we include an irreducible term $E$ in the scaling law (Eq.~\eqref{eq:effective-scaling}).
For LeVJEPA we expect $E>0$ because SIGReg, computed on a finite batch, has a positive expectation even when the embeddings follow the target isotropic Gaussian exactly.
To see this, assume that the embeddings of each view are independent samples from $\mathcal{N}(0,I)$ and that the unit projection directions are independent of the embeddings.
Fix one view and one direction index $m$, and condition on the directions $a_{r,m}$.
The projected samples $X_1,\dots,X_{b_{\rm tot}}$, with $b_{\rm tot}=Rb$, are then independent standard Gaussians, and their empirical and population characteristic functions are
\begin{equation}
    \widehat\phi(\omega)
    =\frac{1}{b_{\mathrm{tot}}}
      \sum_{j=1}^{b_{\mathrm{tot}}}e^{\mathrm{i}\omega X_j},
    \qquad
    \phi_0(\omega)=e^{-\omega^2/2}.
\end{equation}
Since the $X_j$ are independent and $|e^{\mathrm{i}\omega X_j}|^2=1$,
\begin{equation}
    \mathbb E\!\left[
        |\widehat\phi(\omega)-\phi_0(\omega)|^2
    \right]
    =\frac{1-|\phi_0(\omega)|^2}{b_{\mathrm{tot}}}
    =\frac{1-e^{-\omega^2}}{b_{\mathrm{tot}}}.
\end{equation}
The batch-size prefactor $Rb$ in Eq.~\eqref{eq:sigreg-loss} cancels this denominator, and averaging over views and directions does not change the expectation.
Without quadrature, the expectation is therefore
\begin{equation}
\begin{aligned}
    \mathbb E[\ell_{\mathrm{SIGReg}}]
    &=\int_{\mathbb R}
      (1-e^{-\omega^2})e^{-\omega^2/2}\,\mathrm d\omega\\
    &=\sqrt{2\pi}\left(1-\frac{1}{\sqrt{3}}\right)
      \approx 1.0594.
\end{aligned}
\end{equation}

With the SIGReg quadrature we use in practice, the same expectation is $\sum_k w_k(1-e^{-\omega_k^2})\approx1.05246$, where $w_k$ combines the quadrature weight and the Gaussian window. At $\lambda=0.06$, SIGReg thus contributes about $0.0631$ to the loss even when the embeddings are exactly Gaussian.

\subsection{Effective Data and Capacity}
\label{app:effective-scaling}

Here we derive the effective data and capacity used in Eq.~\eqref{eq:effective-scaling}. Throughout this section, $N$ counts encoder parameters, $M_s$ counts available video segments (sampling slots) in source $s$, and $T_s$ counts cumulative clip draws from that source. Thus $D=\sum_s M_s$ is the total corpus size and $T=\sum_s T_s$ is total training exposure. The effective exposure $D_{\rm eff}$ is expressed in clip-draw units, with repeated visits discounted.

\medskip

\noindent\textbf{Effective data.} For each dataset source, segments are visited without replacement during each pass. We assume that passes beyond the first have exponentially decaying marginal contribution. Defining $e_s=T_s/M_s$ and $r_s=\max(e_s-1,0)$ and integrating this marginal contribution gives
\begin{equation}
\begin{aligned}
    D_{\mathrm{eff}}
    &=\sum_s M_s
      \left[
        \min(e_s,1)
        +\int_0^{r_s}e^{-u/\tau_D}\,\mathrm{d}u
      \right]\\
    &=\sum_s M_s
      \left[
        \min(e_s,1)
        +\tau_D\left(1-e^{-r_s/\tau_D}\right)
      \right].
\end{aligned}
\label{eq:app-effective-exposure}
\end{equation}
Here $\tau_D>0$ is a decay parameter and is shared across all dataset sources. The marginal effective data per additional clip is therefore
\begin{equation}
    \frac{\partial D_{\mathrm{eff}}}{\partial T_s}
    =
    \begin{cases}
        1, & e_s\leq 1,\\
        e^{-(e_s-1)/\tau_D}, & e_s>1.
    \end{cases}
\end{equation}
If $e_s\leq1$ for every source, $D_{\rm eff}=T$. At fixed corpus size, as every source is revisited extensively,
$D_{\rm eff}\rightarrow(1+\tau_D)D$.

\medskip

\noindent\textbf{Reference capacity.} For effective data we have a clear cutoff of one pass, but for model capacity we do not have a clear threshold beyond which point additional parameters will have diminishing returns (we make the assumption that under limited data, increasing model capacity to a certain point will have diminishing returns). Thus, we need a notion of reference capacity $K(S_{\rm seen})$. We derive it from the infinite-data law
\begin{equation}
    \ell_0(N,T)
    =E+AN^{-\alpha}+BT^{-\beta},
    \qquad
    C=\kappa N^qT.
\label{eq:app-reference-law}
\end{equation}
We then set $N_{\rm eff}=N$ and $D_{\rm eff}=T$. At fixed compute, substituting $T=C/(\kappa N^q)$ gives 
\begin{equation}
    \ell_0
    \left(N,\frac{C}{\kappa N^q}\right)
    =
    E+AN^{-\alpha}
    +B\left(\frac{C}{\kappa}\right)^{-\beta}N^{q\beta}.
\end{equation}
Differentiating with respect to $\log N$ at fixed $C$ yields
\begin{equation}
    \left.
    \frac{\partial\ell_0}{\partial\log N}
    \right|_C
    =
    -\alpha AN^{-\alpha}
    +q\beta BT^{-\beta}.
\end{equation}
The stationary point therefore satisfies
\begin{equation}
    \alpha AN^{-\alpha}
    =
    q\beta BT^{-\beta}.
\label{eq:app-marginal-balance}
\end{equation}

This condition balances the marginal benefit of increasing model size against the loss of training exposure required to keep compute fixed. We can then use this balance to define a reference capacity. With $S_{\mathrm{seen}}=\sum_s\min(T_s,M_s)$, replacing $T$ by $S_{\mathrm{seen}}$ in Eq.~\eqref{eq:app-marginal-balance} and solving for $N$ gives
\begin{equation}
    K(S_{\mathrm{seen}})
    =
    \left(
        \frac{\alpha A}{q\beta B}
    \right)^{1/\alpha}
    S_{\mathrm{seen}}^{\beta/\alpha}.
\label{eq:app-reference-capacity}
\end{equation}

\medskip

\noindent\textbf{Effective capacity.} By the assumption above, we discount additional parameters beyond the reference capacity: 
\begin{equation}
\begin{aligned}
    N_b
    &=\min\{N,K(S_{\rm seen})\},\\
    r_N
    &=N/N_b-1,\\
    N_{\mathrm{eff}}
    &=N_b
      \left[
        1+\int_0^{r_N}e^{-u/\tau_N}\,\mathrm{d}u
      \right]\\
    &=N_b
      \left[
        1+\tau_N
        \left(1-e^{-r_N/\tau_N}\right)
      \right].
\end{aligned}
\label{eq:app-effective-capacity}
\end{equation}

\subsection{Scaling Law Fits with Log-Huber Loss}
\label{app:log-huber-fit}

To fit the scaling law with our actual data, we follow~\citet{hoffmann2022training} and apply the Huber penalty to the log residual
$r_{j,i}=\log(\widehat{\ell}_{j,i}/\ell_{j,i})$ ($\ell_{j,i}$ is the test loss measured at checkpoint $i$ of training run $j$ and $\widehat{\ell}_{j,i}$ is the loss predicted by the scaling law):
\begin{equation}
    H_\delta(r)=
    \begin{cases}
        \frac{1}{2}r^2, & |r|\leq\delta,\\
        \delta(|r|-\frac{1}{2}\delta), & |r|>\delta,
    \end{cases}
    \qquad \delta=10^{-3}.
    \label{eq:log-huber-penalty}
\end{equation}
For small errors, $r\simeq(\widehat{\ell}-\ell)/\ell$, so the penalty is quadratic below approximately $0.1\%$ relative error and linear above it. The logarithm acts on total loss, including $E$. Eq.~\eqref{eq:scaling-fit-objective} averages penalties within each trajectory, giving each run the same weight. For numerical conditioning, we write the predicted loss as
\begin{equation}
    \widehat{\ell}
    = E
    + \bar A\left(\frac{N_{\mathrm{eff}}}{10^8}\right)^{-\alpha}
    + \bar B\left(\frac{D_{\mathrm{eff}}}{10^8}\right)^{-\beta},
    \label{eq:normalized-scaling-fit}
\end{equation}
where $\bar A=A(10^8)^{-\alpha}$ and
$\bar B=B(10^8)^{-\beta}$. At each trial, we recompute $D_{\mathrm{eff}}$ and $N_{\mathrm{eff}}$ from the current parameters as described in Appendix~\ref{app:effective-scaling}, holding $q$ fixed at its FLOP-count estimate from Eq.~\eqref{eq:flop-fit}. We optimize $(E,\log\bar A,\alpha,\log\bar B,\beta,\log\tau_D,\log\tau_N)$ subject to
\[
\begin{gathered}
    E\in[0,0.6],\qquad
    \log\bar A,\log\bar B\in[-16,2],\\
    \alpha,\beta\in[0.02,2],\qquad
    \tau_D,\tau_N\in[10^{-3},10^4].
\end{gathered}
\]
For the joint and nominal-pass fits, we use SciPy's \texttt{least\_squares} solver with \verb|method='trf'|. For each fit, we initialize the solver from three previously fitted parameter vectors and 64 randomized starting points, and retain the converged solution with the lowest objective value. In the second stage of the two-stage fit (Section~\ref{sec:one-pass-fits}), we use the same
objective and refit only $\tau_D$ and $\tau_N$, holding the other
five parameters at their nominal-pass estimates.

\medskip

\noindent\textbf{Evaluation.}
To evaluate our fitted law, we define $e_k=100|\widehat{\ell}_k-\ell_k|/\ell_k$ and report
\[
    \mathrm{MAPE}_{\mathrm{point}}
    =\frac{1}{M}\sum_{k=1}^{M}e_k,
    \qquad
    \mathrm{MaxAPE}=\max_k e_k,
\]
where $M$ is the number of points. For example, for the $M=139$ checkpoints from the held-out ViT-L data-subset runs, the joint fit gives $1.315\%$ and $4.188\%$, respectively. If we instead average the four trajectory MAPEs equally, it gives $1.333\%$. 

In order to test robustness of our fitting, we further perform leave-one-run-out validation. For all 18 production runs, we omit each of the runs in turn and refit all seven parameters using the remaining 17 runs, with the same objective. The numerical search uses 12 random initializations. We evaluate each refit on the saved checkpoints of the omitted run and give each run's MAPE equal weight in the summary. The mean is 1.75\% and the largest run MAPE is 4.07\%.

\medskip

\noindent\textbf{Sensitivity to the Huber threshold.}
Keeping the fitting and evaluation sets fixed, we repeat the analysis with $\delta\in\{10^{-5},10^{-4},3\times10^{-4},10^{-3}\}$. Across these settings, the fresh-data compute exponent $\gamma$ from the joint fit ranges from $0.1507$ to $0.1514$. The checkpoint-weighted MAPE on the held-out ViT-L runs ranges from $1.298\%$ to $1.315\%$, and the mean leave-one-run-out MAPE ranges from $1.744\%$ to $1.751\%$.

\medskip

\noindent\textbf{Sensitivity to the stopping rule.} The main scaling law is fitted to checkpoints up to the converged checkpoint of each run. To test the sensitivity of the fit to this choice, we extend the trajectories of the six full-corpus runs beyond their converged checkpoints to update 270,000, the last evaluation before the cooldown that follows the second pass over BVD, and repeat the joint log-Huber fit on the 18 runs. Over this additional training, the test loss decreases by 1.05\% to 2.74\% across the six runs. The refit increases $\alpha$ by 4.9\% and $\beta$ by 4.8\%, whereas the fresh-data compute-optimal allocation is nearly unchanged, with each of $a$, $b$, and $\rho$ shifting by less than $0.001$ (since these depend on the exponents only through the ratio $\alpha/\beta$). The MAPE on the held-out ViT-L runs increases from 1.31\% to 1.53\%.

\medskip

\noindent\textbf{Matched endpoints before and after cooldown.}
We fit the main scaling law to test losses measured during the constant-learning-rate phase. For downstream evaluation, we use checkpoints after cooldown (Section~\ref{sec:downstream}). To see whether the test loss scales similarly after cooldown, we fit Eq.~\eqref{eq:effective-scaling} separately to the last available constant-learning-rate measurement before cooldown and the measurement at the end of cooldown. Both fits use the same runs. We use the actual number of clip draws at each checkpoint, including the additional draws during cooldown.

Cooldown does bring noticeable improvement in test loss. However, the fitted model and data exponents change only slightly, and the derived fresh-data exponent $\gamma$ changes by about $6\times10^{-4}$, rounding to $0.185$ in both fits (Table~\ref{tab:log-huber-cooldown}).  The agreement between the two fits suggests that the scaling trends observed before cooldown persist at the checkpoints used for downstream evaluation. Together with the correlations between measured test loss after cooldown and downstream performance in Figure~\ref{fig:downstream-loss}, this supports using the scaling law to identify promising pretraining configurations for downstream tasks.

\begin{table}[h]
    \centering
    \small
    \renewcommand{\arraystretch}{1.12}
    \caption{\small Matched fits before and after cooldown.
    Each fit uses one endpoint from the same runs.
    The fresh-data compute-optimal allocations follow
    \(N_\star\propto C^a\) and \(T_\star\propto C^b\)
    (Eq.~\eqref{eq:app-fresh-exponents}).}
    \label{tab:log-huber-cooldown}
    \begin{tabular}{@{}lrrrrr@{}}
        \toprule
        Endpoint & \(\alpha\) & \(\beta\) & \(\gamma\) & \(a\) & \(b\) \\
        \midrule
        Before cooldown & 0.301 & 0.438 & 0.185 & 0.614 & 0.421 \\
        After cooldown  & 0.310 & 0.425 & 0.185 & 0.599 & 0.436 \\
        \bottomrule
    \end{tabular}
\end{table}

\subsection{Ablation of Effective Data and Capacity}
\label{ablation_effective}

We perform ablation studies on whether the data-constrained scaling law actually fits better than naive scaling laws. We compare three variants of Eq.~\eqref{eq:effective-scaling}. The baseline assumes no discounting of data and model capacity with $D_{\rm eff}=T$ and $N_{\rm eff}=N$. The second, effective-data variant uses $D_{\rm eff}$ as previously defined in Eq.~\eqref{eq:app-effective-exposure} and keeps $N_{\rm eff}=N$. The third is our full data-constrained model. We then fit the parameters of each variant on the same runs and then evaluate on the same four held-out ViT-L data-subset runs.

\begin{table}[h]
    \centering
    \small
    \caption{\small Scaling-law ablation.}
    \label{tab:effective-resource-ablation}
    \setlength{\tabcolsep}{5pt}
    \renewcommand{\arraystretch}{1.3}
    \begin{tabular}{@{}lrrr@{}}
        \toprule
        Scaling model & Fitting RMSE
            & \shortstack{Held-out ViT-L\\MAPE (\%)}
            & \shortstack{Leave-one-run-out\\MAPE (\%)} \\
        \midrule
        Baseline               & 0.03425 & $4.40$ & 9.05 \\
        Effective data               & 0.00961 & $1.44$ &  3.51 \\
        Effective data \& model capacity  & 0.00578 & $1.33$  & 1.75\\
        \bottomrule
    \end{tabular}
\end{table}

As we observe from the table, accounting for data repetition reduces the error the most, reducing the held-out ViT-L MAPE from 4.40\% to 1.44\% and leave-one-run-out MAPE from 9.05\% to 3.51\%. Adding the model capacity correction gives a smaller further reduction of the held-out ViT-L MAPE to 1.33\% and leave-one-run-out MAPE to 1.75\%.

\subsection{Derivation of Compute-Optimal Allocation}
\label{app:compute-optimal-derivation}

We first consider training on a fixed corpus and derive the optimal allocation of a fixed compute budget between encoder size and data size. We then derive the local slope of the compute-optimal loss. Finally, we derive how the optimal allocation and loss scale with compute assuming infinite data. 

\medskip

\noindent\textbf{Allocation on a fixed corpus.} At fixed compute $C$, we minimize the predicted loss over $\log T$ and the encoder size will then be $N=(C/(\kappa T))^{1/q}$. To do so we find the optimum when $\frac{\mathrm{d}\widehat{\ell}}{\mathrm{d}\log T}=0$. Since $\left.\mathrm{d}\log N/\mathrm{d}\log T\right|_C=-1/q$, we have
\[
    G(N,T)
    \equiv \left.\frac{\mathrm{d}\widehat{\ell}}{\mathrm{d}\log T}\right|_C
    = \underbrace{-\frac{1}{q}
        \left.\frac{\partial\widehat{\ell}}{\partial\log N}\right|_T}
        _{\text{smaller encoder}}
      + \underbrace{
        \left.\frac{\partial\widehat{\ell}}{\partial\log T}\right|_N}
        _{\text{more clip draws}}.
\]
We now derive these two terms respectively. We write $\widehat{\ell}-E=L_N+L_D$, with $L_N=AN_{\mathrm{eff}}^{-\alpha}$ and $L_D=BD_{\mathrm{eff}}^{-\beta}$. With fixed sampling weights $w_s$,
source $s$ receives $T_s=w_sT$ draws, so $D_{\mathrm{eff}}$ and
$S_{\mathrm{seen}}$ depend only on $T$. At fixed $T$, changing $N$
therefore affects only $L_N$. Defining
$\nu=\left.\partial\log N_{\mathrm{eff}}/\partial\log N\right|_T$,
we obtain $\left.\partial\widehat{\ell}/\partial\log N\right|_T
=-\alpha\nu L_N$, so the first term contributes
$\alpha\nu L_N/q$ to $G$.

For the second term, at fixed $N$, more clip draws increase the effective data size $D_{\rm eff}$, which lowers the data loss. The chain rule gives 
\[
    \left.\frac{\partial L_D}{\partial\log T}\right|_N
    =
    \underbrace{\frac{\mathrm{d}L_D}{\mathrm{d}\log D_{\mathrm{eff}}}}
               _{-\beta L_D}
    \underbrace{\frac{\mathrm{d}\log D_{\mathrm{eff}}}{\mathrm{d}\log T}}
               _{\eta_D}
    = -\beta\eta_D L_D.
\]
At fixed $N$, drawing more clips can expose the encoder to more
distinct segments. This raises the reference capacity $K$, which can
increase $N_{\mathrm{eff}}$ and lower the model loss
$L_N=AN_{\mathrm{eff}}^{-\alpha}$.

To see how much $N_{\mathrm{eff}}$ responds to $K$, write Eq.~\eqref{eq:effective-capacity} as $N_{\mathrm{eff}}=Kf(N/K)$.
If $N$ and $K$ both increase by $1\%$, their ratio stays fixed and
$N_{\mathrm{eff}}$ also increases by $1\%$. To first order, the two
effects add, so the partial log slopes with respect to $N$ and $K$
sum to one. Holding $T$ fixed also holds $K$ fixed, so $\nu$ is the
slope with respect to $N$ at fixed $K$. This leaves $1-\nu$ for
the slope with respect to $K$ at fixed $N$.

Since $K\propto S_{\mathrm{seen}}^{\beta/\alpha}$, its log slope
with respect to $T$ is $(\beta/\alpha)\sigma$, where
$\sigma=\mathrm{d}\log S_{\mathrm{seen}}/\mathrm{d}\log T$.
The chain rule gives
\[
    \left.\frac{\partial L_N}{\partial\log T}\right|_N
    =
    \underbrace{\frac{\mathrm{d}L_N}{\mathrm{d}\log N_{\mathrm{eff}}}}
               _{-\alpha L_N}
    \underbrace{\left.
        \frac{\partial\log N_{\mathrm{eff}}}{\partial\log K}\right|_N}
               _{1-\nu}
    \underbrace{\frac{\mathrm{d}\log K}{\mathrm{d}\log T}}
               _{(\beta/\alpha)\sigma}
    = -\beta\sigma(1-\nu)L_N.
\]
Combining the contributions gives
\begin{equation}
    G(N,T)
    = \frac{\alpha\nu}{q}L_N
      - \beta\eta_D L_D
      - \beta\sigma(1-\nu)L_N.
    \label{eq:app-finite-marginal-balance}
\end{equation}
At the optimum, $G(N_{\rm opt},T_{\rm opt})=0$. The loss increase from shrinking the encoder balances the loss reductions from greater effective exposure and any increase in reference capacity.

\medskip

\begin{figure}[h]
    \centering
    \includegraphics[width=.5\linewidth]
        {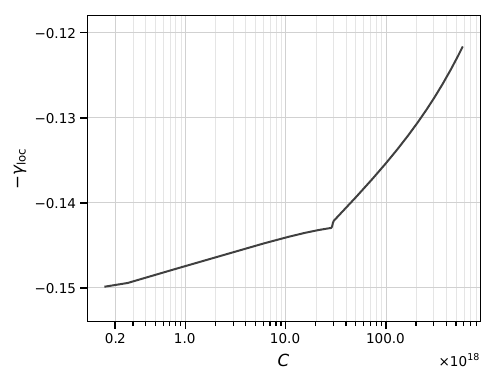}
    \caption{\small\textbf{Local slope of the compute-optimal loss on the
    full corpus.} The curve gives the log--log slope
    $-\gamma_{\mathrm{loc}}(C)$ of the dashed curve in
    Figure~\ref{fig:scaling-overview}(a).}
    \label{fig:app-local-loss-slope}
\end{figure}

\noindent\textbf{Local slope of the compute-optimal loss.} To derive the slope of the compute-optimal loss, we note that from above, at the optimum $T_{\rm opt}(C)$, $\left.\frac{\partial\widehat{\ell}}{\partial\log T}\right|_C=0$. By the chain rule,
\begin{equation}
    \frac{\mathrm{d}(\widehat{\ell}_{\mathrm{opt}}(C)-E)}{\mathrm{d}\log C}
    =
    \left.\frac{\partial (\widehat{\ell}_{\mathrm{opt}}(C)-E)}{\partial\log C}\right|_T
    +
    \left.\frac{\partial (\widehat{\ell}_{\mathrm{opt}}(C)-E)}{\partial\log T}\right|_C
    \frac{\mathrm{d}\log T_{\rm opt}}{\mathrm{d}\log C}.
\end{equation}
The second term vanishes. For the first term, given $T$ fixed, then $L_D$ and $K$ are fixed. And $C=\kappa N^qT$ gives $\left.\partial\log N/\partial\log C\right|_T=1/q$. We obtain
\begin{equation}
    \left.\frac{\partial (\widehat{\ell}_{\mathrm{opt}}(C)-E)}{\partial\log C}\right|_T
    =
    \left.\frac{\partial L_N}{\partial\log C}\right|_T
    =
    (-\alpha L_N)\,\nu\,\frac{1}{q}.
\end{equation}
As we have $\widehat{\ell}_{\mathrm{opt}}(C)-E=L_N+L_D$, we have
\begin{equation}
    \gamma_{\mathrm{loc}}(C)
    \equiv
    -\frac{\mathrm{d}\log(\widehat{\ell}_{\mathrm{opt}}-E)}
          {\mathrm{d}\log C}
    =
    \frac{\alpha\nu}{q}\frac{L_N}{L_N+L_D}.
    \label{eq:app-local-compute-exponent}
\end{equation}
Eq.~\eqref{eq:app-local-compute-exponent} also applies on any interval where $T_{\rm opt}(C)$ stays fixed at the one-pass boundary. At the optimum, $G(N_{\rm opt},T_{\rm opt})=0$, thus $\left(\frac{\alpha\nu}{q}-\beta\sigma(1-\nu)\right)L_N= \beta\eta_D L_D.$ Substituting this relation into
Eq.~\eqref{eq:app-local-compute-exponent} yields
\begin{equation}
        \gamma_{\mathrm{loc}}(C)
    =
    \frac{\alpha\beta\eta_D\nu}
         {\alpha\nu+q\beta\eta_D-q\beta\sigma(1-\nu)}.
\end{equation}
Taking $\nu\simeq1$, when effective model size grows nearly proportionally to actual encoder size at fixed $K$, this expression gives $\gamma_{\mathrm{loc}}(C)\simeq
\alpha\beta\eta_D/(\alpha+q\beta\eta_D)$ as in Eq.~\eqref{eq:local-exponent}. Figure~\ref{fig:app-local-loss-slope} plots the local log--log slope $-\gamma_{\mathrm{loc}}$ on the full corpus. The local slope is $-0.150$ at $0.2$~EFLOPs and $-0.128$ at $300$~EFLOPs. The average slope is $-0.143$.

We notice that there is a turning point in the curve. This corresponds to the first BVD pass boundary. At this point $S_{\rm seen}$ reaches the corpus size and $\sigma$ drops to 0. The boundary minimizes the loss when \(G\) is negative just below it and positive just above it. For the fitted law, the optimum stays at the boundary from \(28.86\) to \(29.88\)~EFLOPs, so additional compute increases only \(N_{\mathrm{opt}}\) over this interval (Figure~\ref{fig:compute-optimal-fixed-corpus}(c)). This creates
the kink at each end of the interval in the optimal allocation. The slope \(\mathrm{d}\log T_{\mathrm{opt}}/\mathrm{d}\log N_{\mathrm{opt}}\) is \(0.845\) just below the interval, zero within it, and \(0.615\) just above it.

\medskip

\noindent\textbf{Allocation on fresh data.} If we have enough fresh segments, $S_{\rm seen}=D_{\rm eff}=T$. Solving the marginal balance in Eq.~\eqref{eq:app-marginal-balance} together with $C=\kappa N^qT$ gives a unique minimizer,
\begin{equation}
    N_\star(C)
    =\left[
        \frac{\alpha A}{q\beta B}
        \left(\frac{C}{\kappa}\right)^\beta
      \right]^{1/(\alpha+q\beta)},
    \qquad
    T_\star(C)=\frac{C}{\kappa N_\star(C)^q}.
    \label{eq:app-fresh-optimum}
\end{equation}
At fixed $C$, the reference loss $\ell_0$ (Eq.~\eqref{eq:app-reference-law}) is strictly convex in $\log N$,
so this stationary point is its unique minimum. The balance
condition also gives $N_\star=K(T_\star)$, so
$N_{\mathrm{eff}}=N_\star$ at this allocation. Since
$N_{\mathrm{eff}}\leq N$, the reference law gives a lower bound
on the full predicted loss for any allocation on fresh data.
The pair $(N_\star,T_\star)$ attains this bound and therefore
minimizes the full loss as well. 

The optimal allocations consequently scale as
\begin{equation}
    N_\star\propto C^{\beta/(\alpha+q\beta)},\qquad
    T_\star\propto C^{\alpha/(\alpha+q\beta)},\qquad
    T_\star\propto N_\star^{\alpha/\beta}.
    \label{eq:app-fresh-exponents}
\end{equation}
At this allocation, the model and data terms have the same
compute exponent, giving
\begin{equation}
    \ell_\star-E
    \propto C^{-\alpha\beta/(\alpha+q\beta)}.
    \label{eq:app-optimal-excess-loss}
\end{equation}
We evaluate these expressions using the nominal-pass coefficients
from Section~\ref{sec:one-pass-fits} for the fresh-data projection,
and using the main-law coefficients for its fresh-data limit.

\section{Pretraining Loss Curves}
\label{app:pretraining-loss-trajectories}

We present the training and test loss curves for the six full-corpus runs and the ViT-B, ViT-L, and ViT-H data-subset pretraining runs. 

\begin{figure}[!h]
    % \centering
    \includegraphics[width=\linewidth]{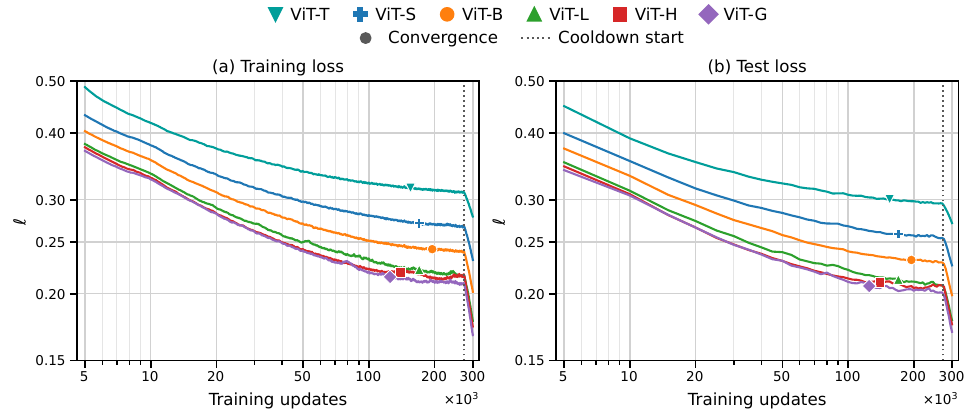}
    \caption{\small\textbf{Pretraining loss on the full corpus.}
    (a) Training loss and (b) test loss $\ell$ as a function of the number of training updates for the six full-corpus runs, from ViT-T to ViT-G, on logarithmic axes. Markers indicate the converged checkpoint of each run. The vertical dotted line marks the start of the learning-rate cooldown at update 272,147, after two passes over BVD.}
\end{figure}

\begin{figure}[!h]
    % \centering
    \includegraphics[width=\linewidth]{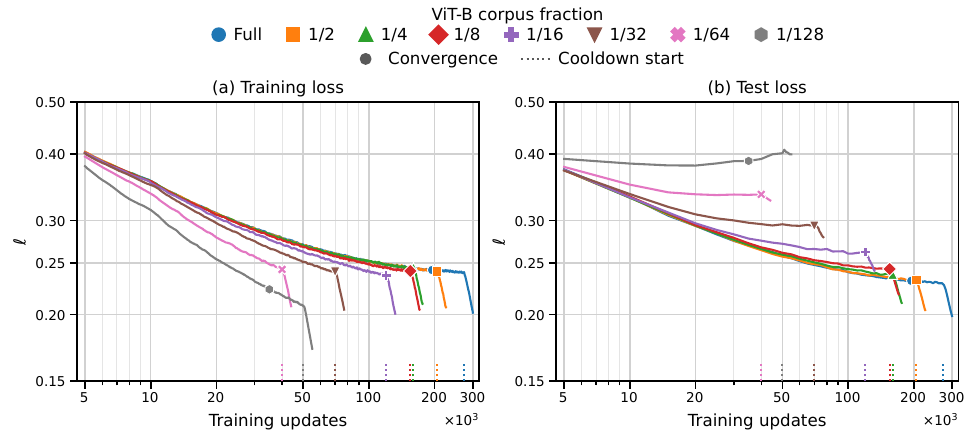}
    \caption{\small\textbf{ViT-B pretraining loss by corpus fraction.}
    (a) Training loss and (b) test loss $\ell$ as a function of the number of training updates for ViT-B trained on the full corpus and on fractions $1/2, 1/4, \ldots, 1/128$ of the corpus, on logarithmic axes. Markers indicate the converged checkpoint of each run, and short ticks mark the start of its learning-rate cooldown.}
\end{figure}

\begin{figure}[!h]
    % \centering
    \includegraphics[width=\linewidth]{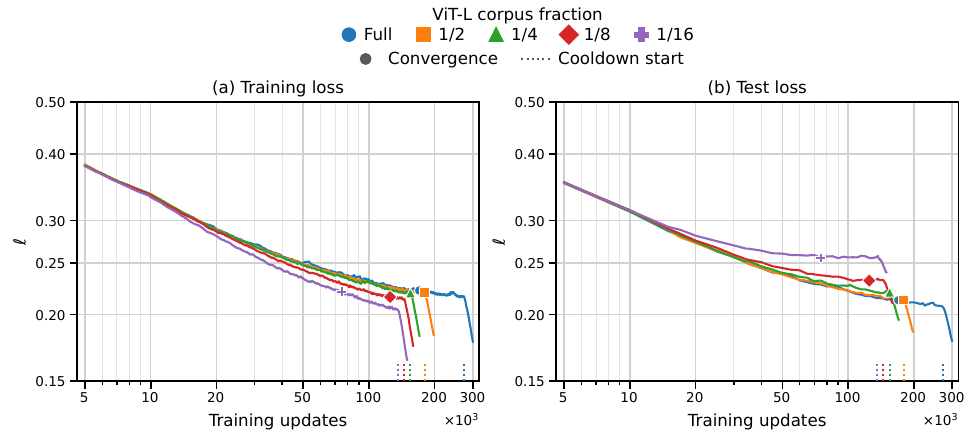}
    \caption{\small\textbf{ViT-L pretraining loss by corpus fraction.}
    (a) Training loss and (b) test loss $\ell$ as a function of the number of training updates for ViT-L trained on the full corpus and on fractions $1/2$, $1/4$, $1/8$, and $1/16$ of the corpus, on logarithmic axes. Markers indicate the converged checkpoint of each run, and short ticks mark the start of its learning-rate cooldown.}
\end{figure}

\begin{figure}[!h]
    % \centering
    \includegraphics[width=\linewidth]{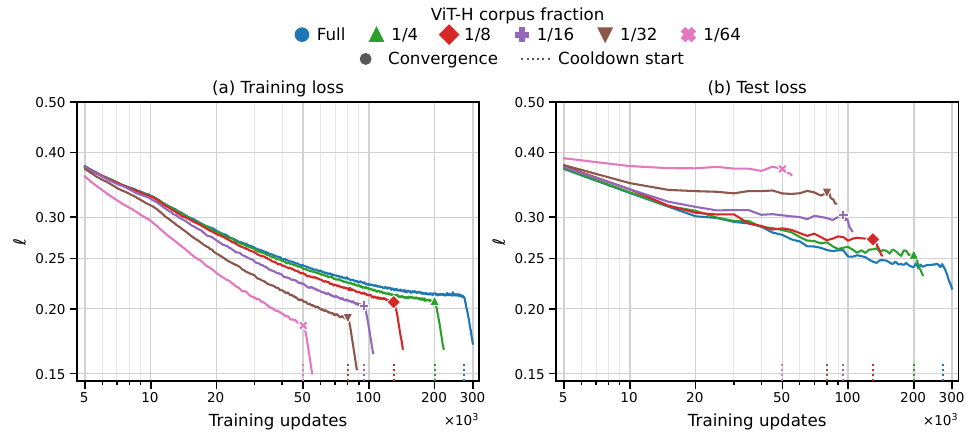}
    \caption{\small\textbf{ViT-H pretraining loss by corpus fraction.}
    (a) Training loss and (b) test loss $\ell$ as a function of the number of training updates for ViT-H trained on the full corpus and on fractions $1/4$, $1/8$, $1/16$, $1/32$, and $1/64$ of the corpus, on logarithmic axes. Markers indicate the converged checkpoint of each run, and short ticks mark the start of its learning-rate cooldown.}
\end{figure}

\section{Downstream Evaluation}
\label{app:downstream-evaluation}

In Section~\ref{sec:downstream}, we showed that the LeVJEPA test loss correlates strongly with downstream performance and that performance generally improves with encoder size. In this appendix, we specify the checkpoints we evaluate, describe the probes and the LIBERO diffusion policy, and report full results.

\medskip

\noindent\textbf{Evaluated checkpoints.} We fit the main scaling law to checkpoints up to convergence, which each encoder reaches at a different point of training. Evaluating the converged checkpoints downstream would therefore compare encoders that differ not only in model size but also in training exposure. For a more useful downstream comparison that isolates the role of the model size, we instead train every full-corpus run for the same training time, two passes over BVD followed by a learning-rate cooldown over an additional 10\% of the updates (Appendix~\ref{app:production-training}). All full-corpus runs meet the convergence criterion before the end of the second pass.

In practice, once the loss stabilizes at convergence, a practitioner selects the checkpoint with the best performance on a chosen metric, so we expect only a small difference between the downstream performance of the checkpoint obtained after two passes over BVD and that of the checkpoint obtained at convergence. Indeed, extending the six full-corpus runs from their convergence checkpoints to the end of the second pass lowers the test loss by only 1\% to 3\%, and refitting the main scaling law with the extended runs changes $\alpha$ and $\beta$ by less than 5\% (Appendix~\ref{app:log-huber-fit}). We do not account for the cooldown in our scaling laws, because it is a step a practitioner would perform in any case before using a checkpoint downstream. Nevertheless, to isolate its effect, we take for each run the test loss measured immediately before the cooldown and the test loss measured at its end, and fit the scaling law separately to these two sets of losses. The exponents of the two fits agree to within about 3\% (Table~\ref{tab:log-huber-cooldown}), which shows that the cooldown has a negligible effect on the scaling exponents.

\subsection{Downstream Probes}
\label{app:downstream-probes}

\noindent\textbf{Probe architecture.} We evaluate the frozen EMA encoders with attentive probes, i.e., small Transformer classifiers trained on the output tokens of the encoder. For ImageNet-1K and SSv2, we follow V-JEPA~2~\citep{assran2025vjepa2} and use a probe of three self-attention blocks, followed by a cross-attention block that pools the tokens with a single learned query, and a linear classifier. Each block uses 16 attention heads, layer normalization, and a GELU MLP with a hidden width four times the probe width. The probe width matches the encoder width, so that the probe size increases with the encoder size (Table~\ref{tab:downstream-probes}). All inputs have a resolution of $224\times224$. Since the encoder operates on video clips, we repeat each image to form an eight-frame clip, and we encode each SSv2 video as two separate eight-frame clips. The probe receives all patch tokens and the \texttt{[CLS]} token of each clip, i.e., no tokens are dropped at evaluation. In addition to the benchmarks shown in the main text, we further evaluate the encoders on ImageNet-V2~\citep{recht2019imagenet}, an extension of ImageNet-1K. We reuse the ImageNet-1K probes without retraining. 

\begin{table}[h]
    \centering
    \small
    \caption{\small Attentive probe configurations for ImageNet-1K and SSv2. Parameter counts exclude the frozen encoder. For each encoder size, the two probes differ only in the number of output classes.}
    \setlength{\tabcolsep}{5pt}
    \renewcommand{\arraystretch}{1.3}
    \label{tab:downstream-probes}
    \begin{tabular}{@{}lrrr@{}}
        \toprule
        Encoder & Probe width & ImageNet-1K parameters (M) & SSv2 parameters (M) \\
        \midrule
        S & 384   & 7.34  & 7.02  \\
        B & 768   & 28.53 & 27.90 \\
        L & 1,024 & 50.36 & 49.51 \\
        H & 1,280 & 78.35 & 77.29 \\
        G & 1,408 & 94.66 & 93.49 \\
        \bottomrule
    \end{tabular}
\end{table}

\medskip

\noindent\textbf{Training and results.} All probes are trained for 20 epochs, and we report the score at the final epoch of probe training. On ImageNet-1K, we additionally fine-tune the encoder jointly with the attentive probe on labeled images for 50 epochs (Section~\ref{sec:downstream}). Table~\ref{tab:downstream-summary} reports the results of the final checkpoints, together with the LIBERO and LIBERO-Plus results after self-supervised robotics fine-tuning. Appendix~\ref{app:libero-policy} describes the LIBERO policy.

\begin{table}[htb]
    \centering
    \small
    \caption{\small Downstream results (\%) for the final cooled encoders and their fine-tuned variants.
    In the LIBERO rows, +FT denotes 100,000 additional self-supervised updates on the robotics mixture.
    ImageNet-V2 evaluates the 20-epoch ImageNet-1K probes on the matched-frequency set.
    }
    \setlength{\tabcolsep}{5pt}
    \renewcommand{\arraystretch}{1.3}
    \label{tab:downstream-summary}
\begin{tabular}{@{}lrrrrr@{}}
\toprule
Benchmark & S & B & L & H & G \\
\midrule
ImageNet-1K top-1 & 69.35 & 74.41 & 75.87 & 76.03 & 76.24 \\
ImageNet-1K top-1 (FT) & 78.73 & 81.79 & 83.12 & 82.29 & 82.05 \\
ImageNet-V2 top-1 & 54.89 & 61.23 & 63.05 & 64.23 & 63.92 \\
SSv2 top-1 & 47.50 & 58.78 & 61.63 & 62.50 & 62.48 \\
K710 top-1 & 60.35 & 65.31 & 68.58 & 68.99 & 68.93 \\

LIBERO success & 69.60 & 84.75 & 81.55 & 88.40 & 86.20 \\
LIBERO-Plus success & 41.92 & 54.25 & 52.29 & 56.26 & 56.34 \\
\midrule
LIBERO success (+FT) & 75.30 & 83.50 & 84.60 & 91.20 & 88.15 \\
LIBERO-Plus success (+FT) & 44.01 & 57.53 & 56.87 & 61.78 & 60.81 \\
\bottomrule
\end{tabular}

\end{table}

\subsection{LIBERO Action Policy}
\label{app:libero-policy}

In this section, we describe the diffusion transformer policy trained on each frozen encoder for the LIBERO and LIBERO-Plus evaluations of Section~\ref{sec:downstream}, and report its success rate by task suite and by perturbation type.

\medskip

\noindent\textbf{Inputs.}
The policy observes the scene through an external camera and a wrist camera. For each camera, the frozen encoder receives two frames, the current frame and the frame four control steps earlier (at the start of an episode, where no earlier frame exists, we repeat the first frame), resized to $224\times224$ and normalized with the ImageNet mean and standard deviation. From each camera, we take the $14\times14$ patch tokens of the current frame from the penultimate block and the \texttt{[CLS]} token from the final block, giving 394 visual tokens in total. The task instruction is encoded by a frozen T5-v1.1-XXL encoder~\citep{raffel2020exploring} into at most 128 tokens of dimension 4,096. The robot state consists of eight values, namely the end-effector position (three), its axis-angle orientation (three), and the two gripper joint positions, and is mapped to a single token. Each input type has its own linear projection followed by layer normalization. All conditioning tokens receive a learned modality embedding. In addition, visual tokens receive a camera embedding, patch tokens a fixed 2D sine-cosine position embedding, and language tokens a learned position embedding.

\medskip

\noindent\textbf{Diffusion transformer.} The policy is a diffusion transformer~\citep[DiT;][]{peebles2023scalable} that generates a chunk of 32 actions, with one token per action. Each action is seven-dimensional (translation, rotation, and gripper command), and the action tokens receive learned position embeddings. Each of the 12 blocks applies self-attention among the action tokens, cross-attention to the visual, language, and state tokens, and a GELU MLP with a hidden width four times the policy width. As in DiT, the flow time enters through a sinusoidal embedding followed by an MLP, and modulates the self-attention and MLP branches, but not the cross-attention branch, through adaptive layer normalization with zero-initialized residual gates (adaLN-Zero). A final linear layer predicts a seven-dimensional velocity for each action token. The policy width matches the encoder width, and all configurations use an attention head dimension of 64 (Table~\ref{tab:libero-policy}).

\begin{table}[h]
    \centering
    \small
    \caption{\small LIBERO policy configurations.
    Parameter counts exclude the frozen visual and text encoders.
    Visual features are zero-padded to 1,024 channels for S/B/L and to 1,408 channels for H/G before the projection.}
    \setlength{\tabcolsep}{5pt}
    \renewcommand{\arraystretch}{1.3}
    \label{tab:libero-policy}
    \begin{tabular}{@{}lrrr@{}}
        \toprule
        Encoder & Policy width & Heads & Policy parameters (M) \\
        \midrule
        S & 384  & 6  & 43.0  \\
        B & 768  & 12 & 166.8 \\
        L & 1,024 & 16 & 294.2 \\
        H & 1,280 & 20 & 458.5 \\
        G & 1,408 & 22 & 553.7 \\
        \bottomrule
    \end{tabular}
\end{table}

\medskip

\noindent\textbf{Flow matching and execution.}
We train the policy with conditional flow matching~\citep{lipman2022flow}. Let $a$ be a normalized 32-step action chunk from the training set and $c$ the conditioning tokens. We sample Gaussian noise $\epsilon\sim\mathcal{N}(0,I)$ and a flow time $\tau\sim\mathcal{U}[0,1]$, form $a_\tau=(1-\tau)\epsilon+\tau a$, and train the diffusion transformer $v_\theta$ to predict the velocity $a-\epsilon$ by minimizing
\begin{equation}
    \ell_{\mathrm{flow}}
    = \mathbb{E}\!\left[\operatorname{MSE}_{\mathrm{valid}}
    \bigl(v_\theta(a_\tau,\tau,c),\,a-\epsilon\bigr)\right],
\end{equation}
where the mean squared error ignores padded actions beyond the end of the episode. At inference, we start from Gaussian noise and integrate the predicted velocity with 10 uniform Euler steps. Action chunking follows ACT~\citep{zhao2023learning} and Diffusion Policy~\citep{chi2023diffusion}, and, as in Diffusion Policy, we execute only the first 16 of the 32 predicted actions before replanning from new observations.

\medskip

\noindent\textbf{Training and evaluation.}
We train a separate policy for each frozen encoder on the 1,693 demonstrations that OpenVLA~\citep{kim2024openvla} retains for the four LIBERO suites, from which no-op actions have been removed. For each action and state dimension, we compute the 1st and 99th percentiles in each of the four suites, take the smallest 1st percentile and the largest 99th percentile as bounds shared across suites, and map this interval linearly to $[-1,1]$. Each policy is trained for 21,360 updates (10 epochs) with a batch size of 128, using AdamW with a learning rate of $10^{-4}$, weight decay 0.01, and momentum coefficients $(0.9,0.95)$. The learning rate increases linearly from 1\% of its peak over the first 1,068 updates and then follows a cosine decay to zero~\citep{loshchilov2017sgdr}, and we clip the gradient norm at 1. For each encoder size, the policies for the pretrained and the fine-tuned encoders start from the same initial weights (seed 7) and are trained on the same batches, noise samples, and flow times, so that the two differ only in the encoder. We evaluate an EMA of the policy weights at the end of training, whose decay increases with the update count $n$ approximately as $1-n^{-3/4}$ and reaches about 0.9994.

Each policy is evaluated, without further training, on 2,000 LIBERO episodes (50 initial states for each of the 40 tasks) and on the 10,030 LIBERO-Plus cases. Following OpenVLA, we let the objects settle for 10 steps at the start of each episode and limit episodes to 220, 280, 300, and 520 steps for the Spatial, Object, Goal, and Long suites, respectively. The inference batch size is 1 on LIBERO and 8 on LIBERO-Plus (1 for the policy on the pretrained ViT-G encoder).

\medskip

\noindent\textbf{Performance breakdown.}
Table~\ref{tab:libero-suite-breakdown} reports the success rates by task suite on both benchmarks, and Table~\ref{tab:libero-perturbation-breakdown} breaks down the LIBERO-Plus success rate by perturbation type.

% Generated by build_breakdown_tables.py from breakdown_data.json.
\begin{table}[h]
    \centering
    \small
    \setlength{\tabcolsep}{3.5pt}
    \caption{\small Success rate (\%) by task suite on LIBERO and LIBERO-Plus. The policies are those of Figure~\ref{fig:downstream-scale}(d,e). Robotics FT denotes self-supervised robotics fine-tuning of the encoder for 100,000 updates before policy training, and ``Overall'' pools all evaluation cases.}
    \setlength{\tabcolsep}{5pt}
    \renewcommand{\arraystretch}{1.3}
    \label{tab:libero-suite-breakdown}
    \begin{tabular}{@{}llrrrrrrrrrr@{}}
        \toprule
        & & \multicolumn{5}{c}{LIBERO} & \multicolumn{5}{c}{LIBERO-Plus} \\
        \cmidrule(lr){3-7}\cmidrule(lr){8-12}
        Encoder & Stage & Spatial & Object & Goal & Long & Overall & Spatial & Object & Goal & Long & Overall \\
        \multicolumn{2}{@{}l}{Evaluation cases} & 500 & 500 & 500 & 500 & 2,000 & 2,402 & 2,518 & 2,591 & 2,519 & 10,030 \\
        \midrule
        S & Pretrained & 71.6 & 86.0 & 75.2 & 45.6 & 69.6 & 45.6 & 52.3 & 43.8 & 26.1 & 41.9 \\
         & Robotics FT & 85.2 & 90.8 & 75.2 & 50.0 & 75.3 & 54.0 & 52.7 & 42.3 & 27.5 & 44.0 \\
        \addlinespace[2pt]
        B & Pretrained & 89.8 & 95.0 & 87.2 & 67.0 & 84.8 & 62.4 & 65.0 & 49.1 & 41.1 & 54.2 \\
         & Robotics FT & 86.2 & 96.6 & 86.6 & 64.6 & 83.5 & 63.7 & 68.7 & 56.2 & 41.9 & 57.5 \\
        \addlinespace[2pt]
        L & Pretrained & 86.2 & 96.6 & 81.4 & 62.0 & 81.6 & 58.3 & 68.2 & 47.1 & 36.0 & 52.3 \\
         & Robotics FT & 91.6 & 95.2 & 85.8 & 65.8 & 84.6 & 61.9 & 68.1 & 56.0 & 41.8 & 56.9 \\
        \addlinespace[2pt]
        H & Pretrained & 92.6 & 96.8 & 88.8 & 75.4 & 88.4 & 63.4 & 69.5 & 51.1 & 41.5 & 56.3 \\
         & Robotics FT & 91.6 & 97.8 & 91.2 & 84.2 & 91.2 & 68.2 & 74.2 & 57.2 & 48.1 & 61.8 \\
        \addlinespace[2pt]
        G & Pretrained & 88.0 & 97.2 & 88.2 & 71.4 & 86.2 & 61.7 & 69.7 & 52.1 & 42.3 & 56.3 \\
         & Robotics FT & 93.0 & 96.2 & 88.6 & 74.8 & 88.2 & 69.8 & 70.5 & 58.4 & 45.1 & 60.8 \\
        \bottomrule
    \end{tabular}
\end{table}

\begin{table}[h]
    \centering
    \small
    \setlength{\tabcolsep}{3.5pt}
    \caption{\small LIBERO-Plus success rate (\%) by perturbation type, namely camera viewpoint, object layout, background texture, lighting, robot initial state, language instruction, and sensor noise. Policies and stages are those of Table~\ref{tab:libero-suite-breakdown}, and ``Overall'' pools all cases.}
    \setlength{\tabcolsep}{5pt}
    \renewcommand{\arraystretch}{1.3}
    \label{tab:libero-perturbation-breakdown}
    \begin{tabular}{@{}llrrrrrrrr@{}}
        \toprule
        Encoder & Stage & Camera & Layout & Textures & Lighting & \shortstack{Robot\\state} & Language & Noise & Overall \\
        \multicolumn{2}{@{}l}{Evaluation cases} & 1,599 & 1,525 & 1,076 & 1,142 & 1,550 & 1,537 & 1,601 & 10,030 \\
        \midrule
        S & Pretrained & 38.1 & 53.3 & 32.8 & 58.1 & 58.6 & 18.5 & 35.9 & 41.9 \\
         & Robotics FT & 36.9 & 57.8 & 28.8 & 61.1 & 63.5 & 21.7 & 38.5 & 44.0 \\
        \addlinespace[2pt]
        B & Pretrained & 40.2 & 65.8 & 48.5 & 77.5 & 71.5 & 29.5 & 51.6 & 54.2 \\
         & Robotics FT & 50.9 & 67.4 & 49.7 & 78.8 & 73.5 & 27.8 & 57.8 & 57.5 \\
        \addlinespace[2pt]
        L & Pretrained & 39.5 & 63.3 & 44.9 & 70.8 & 69.9 & 29.8 & 50.8 & 52.3 \\
         & Robotics FT & 42.2 & 69.4 & 57.2 & 82.7 & 73.4 & 28.1 & 52.7 & 56.9 \\
        \addlinespace[2pt]
        H & Pretrained & 37.6 & 70.3 & 53.0 & 77.0 & 74.3 & 38.3 & 48.7 & 56.3 \\
         & Robotics FT & 50.4 & 69.7 & 62.8 & 81.6 & 76.8 & 36.8 & 60.1 & 61.8 \\
        \addlinespace[2pt]
        G & Pretrained & 45.5 & 67.6 & 43.5 & 80.3 & 74.1 & 33.9 & 52.3 & 56.3 \\
         & Robotics FT & 50.7 & 69.3 & 64.0 & 84.2 & 77.3 & 28.7 & 58.8 & 60.8 \\
        \bottomrule
    \end{tabular}
\end{table}

\end{document}